%% file: main.tex
\documentclass[10pt,twocolumn,letterpaper]{article}

\usepackage[pagenumbers]{cvpr} 

\input{preamble}
\definecolor{cvprblue}{rgb}{0.21,0.49,0.74}
\usepackage[pagebackref,breaklinks,colorlinks,allcolors=cvprblue]{hyperref}

\usepackage{verbatim}
\usepackage{xcolor}
\usepackage{listings}
\usepackage{tcolorbox}
\usepackage{graphicx}

\tcbuselibrary{listings,breakable}

\newcommand{\nickname}{VibeShaping}

\makeatletter
\def\blfootnote{\xdef\@thefnmark{}\@footnotetext}
\makeatother

\title{\nickname{}: Visual-Physical 3D Scene Reconstruction from a Single Image}

\author{\normalsize Tianyi Zhang, Jinxi Li\textsuperscript{*}, Jianing Chen, Yafei Yang, Dongsheng Wang, Zihui Zhang, Shenxing Wei, Bo Yang \\
\normalsize vLAR Group, The Hong Kong Polytechnic University\\
{\tt\small \url{https://vlar-group.github.io/VibeShaping.html} }}

\begin{document}

\twocolumn[{%
\renewcommand\twocolumn[1][]{#1}%
    \maketitle
    \begin{center}
        \vspace{-25pt}
        \centering
        \includegraphics[width=1.0\linewidth]{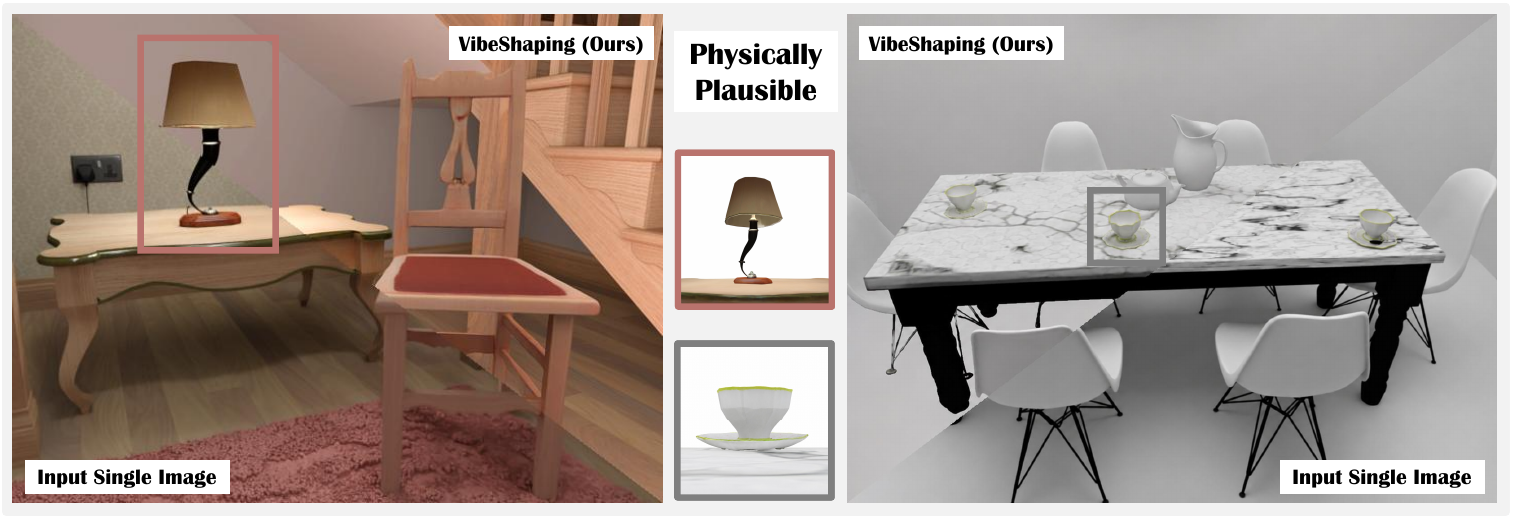}
        \vspace{-22pt}
        \captionof{figure}{\textcolor{black}{Given one input image, our \textbf{\nickname{}} reconstructs complete 3D scenes with physical plausibility and visual fidelity.}}
        \label{fig:opening}
        \vspace{-4pt}
    \end{center}
}]

\blfootnote{\textsuperscript{*}Corresponding author}

\input{sec/0_abstract}    
\input{sec/1_intro}

\input{sec/2_liter}

\input{sec/3_method}

\input{sec/4_exp}

\input{sec/5_conclusion}

\clearpage

\noindent\textbf{LLM Usage Statement}:
We use ChatGPT and Codex to assist with English language editing and code debugging.

{
\small
\bibliographystyle{ieeenat_fullname}
\bibliography{main}
}

\appendix
\input{sec/X_suppl}

\end{document}

%% file: sec/0_abstract.tex
\begin{abstract} 
\addvspace{-8pt}%
Compositional 3D scene reconstruction from a single-view image faces a fundamental dilemma: prioritizing visual alignment induces severe physical interpenetration and instability, while enforcing physical constraints in isolation distorts appearance. To resolve this, we present \textbf{\nickname{}}, a new framework that achieves both visual fidelity and physical plausibility through in-scene geometric shaping. Our pipeline comprises four synergistic modules: a causal scene anchoring module to determine structural dependencies, a coarse-to-fine shape refinement module for collision-free spatial shaping, a visual-physical aligned regeneration module to restore structural integrity, and a differentiable mesh settlement module ensuring simulation-ready stability. Extensive experiments on multiple benchmarks demonstrate superior visual and physical realism.

\end{abstract}

\vspace{-0.5cm}

%% file: sec/1_intro.tex
\section{Introduction}
\label{sec:intro}

Compositional 3D scene generation, which reconstructs an object-decomposable 3D environment from a single-view image, is a core task in computer vision and a key enabler for emerging applications in AR/VR content creation, embodied interaction, and robot planning. Bridging the real-to-sim gap for scalable embodied data generation strictly demands that reconstructed 3D scenes are simultaneously visually faithful to the input observation and physically plausible. While geometric drift compromises spatial correspondence, surface interpenetrations or mechanical instability directly invalidate downstream physics simulation. Satisfying both criteria from a single monocular image, however, remains a fundamental challenge hindered by severe inter-object occlusions and inherent depth ambiguity.

\begin{figure}[t]
    \centering
    \includegraphics[width=0.7\columnwidth]{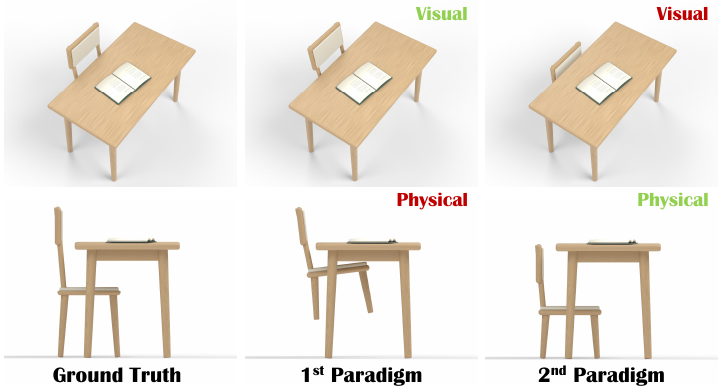}
    \vspace{-0.3cm}
    \caption{Existing methods fall into the dilemma between visual alignment and physical plausibility.}
    \label{fig:dilemma} \vspace{-0.7cm}
\end{figure}

Existing efforts tackle monocular multi-object scene generation primarily through two paradigms, yet both remain trapped in a fundamental dilemma between visual alignment and physical plausibility as illustrated in Figure \ref{fig:dilemma}. The first paradigm prioritizes visual alignment with the input image, either through context-conditioned feed-forward generation (\eg{}, MIDI \cite{Huang2025}, 3D-Fixer \cite{rw2_fixer}, SAM3D \cite{rw2_sam3d}) or by composing independently generated objects via visual matching (\eg{}, Gen3DSR \cite{Dogaru2025}). While faithfully preserving the observed 2D layout, this paradigm fails to guarantee 3D physical plausibility: lacking explicit physical constraints and accurate occlusion reasoning, matching 2D observations with imperfect or bloated object geometries inevitably induces severe surface interpenetration in cluttered regions or gravitational instability. 

To ensure objects obey physical laws, a second paradigm applies physics-based corrections to independently generated objects, but this inevitably sacrifices visual quality. Because these objects are initially created without the 3D scene context, their occluded parts often contain flawed or ``hallucinated" shapes. Trying to resolve collisions afterwards forces an undesirable trade-off between alignment and appearance. Specifically, fixed-shape methods (\eg{}, HoloScene \cite{rw2_holoscene}, REST3D \cite{rw2_rest3d}, and SAGE \cite{rw2_sage}) preserve the object's geometry but must forcibly shift its position away from its true 2D image projection using simulation or tool manipulation, while geometry-alteration methods such as SimuScene \cite{rw2_simuscene} blindly resample shapes in isolation without scene-level guidance, causing the regenerated assets to drift away from the original appearance and layout.

To resolve this dilemma, we present a general framework for recovering 3D scenes from single images, achieving both \textit{visual fidelity} and \textit{physical plausibility}.
Rather than treating objects in isolation, our approach focuses on shaping geometry directly within the 3D scene context. This eliminates hidden shape flaws, allowing objects to satisfy physical contact boundaries while staying precisely aligned with their original 2D input images.

With this motivation, we propose an elegant pipeline to progressively generate, shape, and stabilize 3D objects within a shared scene context. Building upon pre-trained two-stage 3D generators, we inject environmental physical and visual constraints directly into the synthesis loop without retraining. Our pipeline comprises four major components: 
1) a \textbf{causal scene anchoring module} that constructs a hierarchical physical reliance graph to determine the sequential placement order (\eg, placing supporting bases before positioning objects); 
2) a \textbf{coarse-to-fine shape refinement module} that adjusts object layouts and local geometries to ensure physical plausibility; 
3) a \textbf{visual-physical aligned regeneration module} that restores visual fidelity while preserving physical validity established in earlier stages; and 
4) a \textbf{differentiable mesh settlement module} that ensures a fully simulation-ready reconstruction by optimizing in a differentiable simulator.

The core of our pipeline lies in the latter three modules, which collaboratively ensure that every sequentially placed object achieves physical validity without sacrificing visual quality as illustrated in Figure \ref{fig:opening}. Our method is named \textbf{VibeShaping} and our contributions are:
\begin{itemize}
    \item We introduce a general framework for compositional 3D scene reconstruction from single images, resolving the dilemma between visual fidelity and physical plausibility through in-scene geometric shaping.
    \item We propose visual-physical aligned shaping and differentiable mesh settlement to guide object synthesis within a shared scene context, embedding physical constraints directly into the generative loop to prevent geometric distortion and ensure simulation-ready stability.
    \item We demonstrate superior performance in both visual quality and physical realism across standard benchmarks and challenging real-world scenes.
\end{itemize}

%% file: sec/2_liter.tex
\begin{figure*}[t]
\centering
  \includegraphics[width=.99\linewidth]{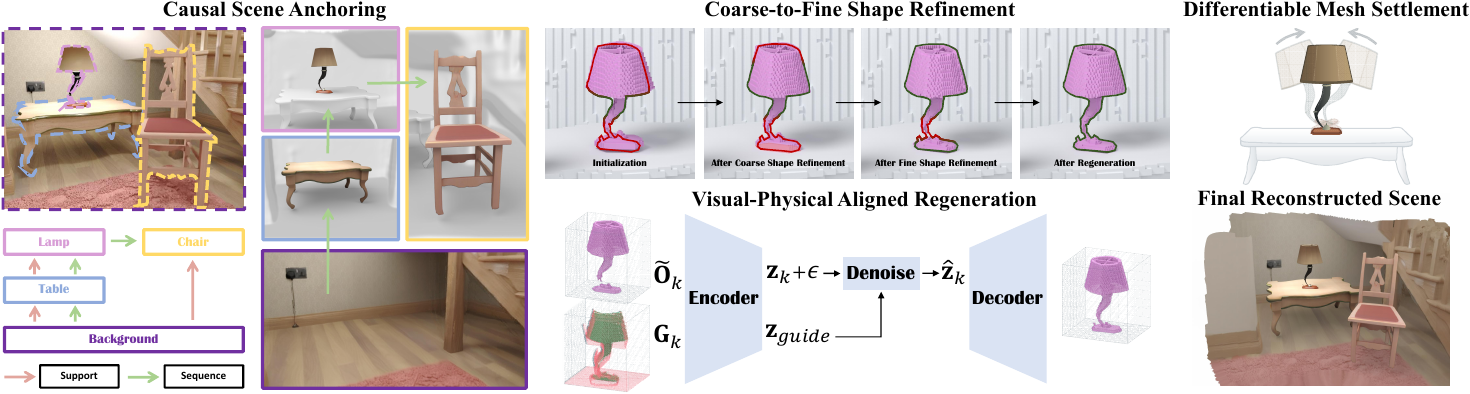}
  \vspace{-0.25cm}
\caption{Our framework integrates four modules: causal scene anchoring, coarse-to-fine shape refinement, visual-physical aligned regeneration, and differentiable mesh settlement, ultimately achieving superior visual-physical reconstruction from a single image.}
\label{fig:method}
\vspace{-0.4cm}
\end{figure*}

\section{Related Work}
\label{sec:related}

\phantom{1w}\textbf{3D Object Modeling.}
Learning-based 3D reconstruction represents objects using explicit geometry~\cite{Chan2016,Fan2017,Groueix2018,Kato2017,chen2025haif,chen2025tokens} or implicit fields~\cite{Mescheder2019,Park2019}. Recent large reconstruction models predict radiance fields, textured meshes, or 3D Gaussians from images~\cite{Hong2024,Wang2024crm,Zhang2024,xu2024instantmesh}. To recover unobserved geometry, generative approaches leverage learned shape priors~\cite{Mittal2022}, diffusion-based guidance~\cite{Poole2023,Liu2023c}, and structured 3D generation~\cite{Roessle2024,trellis,rw2_sam3d}. While these methods enable plausible object reconstruction from limited observations, assembling complete scenes further requires reasoning about object placement and spatial relationships.

\textbf{Single-View 3D Scene Modeling.}
Single-view scene reconstruction must infer both occluded geometry and spatial arrangements. Existing approaches estimate scene structure from depth and geometric cues~\cite{Tulsiani2017c,Chu2023,Gkioxari2019,Dahnert2021,Bochkovskii2025}, retrieve and fit CAD assets~\cite{Izadinia2017,Kuo2020,Yan2023,rw2_diorama}, or recover unseen content through generative view synthesis~\cite{Seo2024,Muller2024,Wang2024,Szymanowicz2025,Chen2025,li2026neomap}. Recent object-centric methods further integrate scene understanding with generative completion. Gen3DSR~\cite{Dogaru2025} combines depth and semantics with per-object reconstruction, while Deep Prior Assembly~\cite{Zhou2024} coordinates pretrained priors through pose, scale, and occlusion reasoning. DepR~\cite{rw2_depr} employs depth-guided diffusion and layout optimization, whereas 3D-Fixer~\cite{rw2_fixer} anchors completion to scene-local partial geometry. Other methods jointly model object geometry and spatial relationships~\cite{Huang2025,rw2_pixarmesh}. Beyond plausible shapes and layouts, coherent scene reconstruction also requires physical compatibility among objects.

\textbf{Physics-Aware 3D Modeling.}
Physical constraints have been integrated into object reconstruction and generation to improve connectivity, stability, and self-support~\cite{Mezghanni2021,Dong2024,Mezghanni2022,Guo2024,Chen2024atlas3d}. At the scene level, physical reasoning has been explored through stability-aware parsing~\cite{Du2018,Kulkarni2019}, simulation-based refinement~\cite{Ni2024,rw2_holoscene}, and contact-aware assembly~\cite{rw2_picasso}. Recent single-image methods further integrate physical constraints into scene reconstruction. CAST~\cite{Yao2025} and REST3D~\cite{rw2_rest3d} employ relational and support constraints for pose refinement. $\phi$-Scene~\cite{rw2_phiscene} combines support-aware assembly with penetration correction and rigid-body settling, while SimuScene~\cite{rw2_simuscene} uses simulation feedback to refine generated geometry. These methods incorporate physical reasoning through pose optimization, sequential assembly, or geometry correction, highlighting the importance of coordinating object completion with physical consistency.

%% file: sec/3_method.tex
\section{\nickname{}}
\label{sec:method}

Given an input image $\boldsymbol{I}\in\mathbb{R}^{H\times W\times 3}$, our framework reconstructs the objects and background in the scene to simultaneously satisfy visual observations and physical plausibility, ensuring: 1) strict collision-free relationships among objects and the background, and 2) gravitational stability with proper physical support. As illustrated in Figure \ref{fig:method}, our model comprises four tightly coupled modules. First, the \textbf{causal scene anchoring module} determines the construction order of objects by inferring their physical dependencies within the scene, as described in Section~\ref{sec:method_causal}. Second, the \textbf{coarse-to-fine shape refinement module} progressively optimizes layout and local geometries of objects to establish physically reliable shape proxies, as detailed in Section~\ref{sec:method_shaping}. Third, the \textbf{visual-physical aligned regeneration module} re-injects the refined shapes into a generative prior to eliminate structural distortions, as described in Section~\ref{sec:method_regeneration}. Fourth, to achieve robust stability, the \textbf{differentiable mesh settlement module} refines the local geometry and physical properties via physics simulation to make it fully simulation-ready, as discussed in Section~\ref{sec:method_stable}.

\subsection{Preliminary}\label{sec:method_preliminary}
Following previous methods \cite{Huang2025, rw2_fixer, rw2_sam3d, Dogaru2025}, we leverage foundation models to extract isolated objects $\mathbf{I}_i \in \mathbb{R}^{H \times W \times 3}$, masks $\mathbf{M}_i \in \{0, 1\}^{H \times W}$, and depth maps $\mathbf{D}_i \in \mathbb{R}^{H \times W}$ for individual objects from an input image, denoted as sets $\{\mathbf{I}_i\}$, $\{\mathbf{M}_i\}$, and $\{\mathbf{D}_i\}$, respectively, where $i$ indexes the $i$-th object. Based on these priors, existing object generation models follow a two-stage reconstruction paradigm to get object meshes. In the first stage, a network $F_{\text{stage1}}$ predicts the 3D occupancy field $\mathbf{O}_i: [0, 1]^3 \to [0, 1]$ of the $i$-th object within its normalized local canonical space. In the second stage, a decoder network $F_{\text{stage2}}$ takes the predicted occupancy field and the input image $\mathbf{I}_i$ to generate the complete 3D mesh $\mathbf{S}_i$ and its appearance:
\begin{equation}
    \mathbf{O}_i = F_{\text{stage1}}(\mathbf{I}_i, \mathbf{M}_i, \mathbf{D}_i), \quad \mathbf{S}_i = F_{\text{stage2}}(\mathbf{O}_i, \mathbf{I}_i).
\end{equation}

Furthermore, we can readily obtain an initial spatial layout for the scene from the generation model or via lightweight optimization. For the $i$-th object, this initial layout is parameterized by a rotation matrix $\mathbf{R}_i \in SO(3)$, a translation vector $\mathbf{T}_i \in \mathbb{R}^3$, and a scaling factor $s_i \in \mathbb{R}$. These parameters transform the generated object from its canonical space into the global world coordinate system. Consequently, for any 3D point $\mathbf{x} \in \mathbb{R}^3$ in the world coordinate system, the occupancy field of the $i$-th object in world coordinates, denoted as $\mathbf{O}_i^{\text{world}}(\mathbf{x})$, is defined by applying the inverse spatial transformation to query the local canonical occupancy. More details are provided in Appendix \ref{app:foundation_models}.
\begin{equation}
    \mathbf{O}_i^{\text{world}}(\mathbf{x}) = \mathbf{O}_i(s_i^{-1} \mathbf{R}_i^{-1} (\mathbf{x} - \mathbf{T}_i)).
\end{equation}

\subsection{Causal Scene Anchoring Module}\label{sec:method_causal}
Given the coarse geometries $\{\mathbf{S}_i\}$ and initial spatial layouts $\{\mathbf{O}_i^{\text{world}}\}$ obtained from the preliminary stage, a straightforward scene reconstruction approach would be to jointly optimize all objects simultaneously using RGB-D alignment and physical penalty losses. However, in complex scenes, this unguided joint optimization is heavily under-constrained. It is prone to severe local minima traps, resulting in heavy object interpenetrations, floating artifacts, and computational instability, primarily because it neglects the inherent structural hierarchy of the physical world.

In practice, physical scenes are naturally constructed following a causal order. For instance, a room's structure must exist before a table can be placed, and the table must be present before a plate or cup can rest upon it. Consequently, the optimal geometry and pose of the cup depend directly on the supporting surface of the table, whereas the table's state remains independent of the cup. To reflect this intuition, we formulate scene generation as a causal sequential process. Let the full scene state be $S$, and the state of the $i$-th object be $O_i$. The joint distribution of the scene can be factorized as an autoregressive generation problem:
\begin{equation}
    P(S) = \prod_{i=1}^{N} P(O_i \mid O_{<i}),
\end{equation}
where $N$ is the total number of objects in the scene. This formulation ensures that the optimization of the current object $O_i$ is strictly conditioned on the physical context of the previously anchored objects $O_{<i}$.

According to this causal formulation, we construct a directed Physical Constraint Graph. Specifically, we query a Vision-Language Model (VLM) with the input image to infer pairwise support and dependency relationships among all detected objects. By designating the background environment (\textit{e.g.}, the ground or walls) as the fixed root node, we derive a physical reliance graph $\mathcal{G}$, as illustrated in Figure \ref{fig:method}. More details on the reliance graph are in Appendix \ref{app:graph_detail}. Performing a topological sort toward the leaf nodes yields a deterministic linear placement sequence $\mathcal{Q}$:
\begin{equation}
    \mathcal{Q}: O_{bg} \rightarrow O_1 \rightarrow O_2 \rightarrow \dots \rightarrow O_i \rightarrow \dots \rightarrow O_N,
     \vspace{-5pt}
\end{equation}
where $O_{bg}$ denotes the background root node. This extracted causal sequence dictates the exact order in which objects are progressively inserted into the scene, serving as the foundational timeline for the shape refinement and mesh settlement detailed in Sections~\ref{sec:method_shaping}$\&$\ref{sec:method_regeneration} and~\ref{sec:method_stable}.

\subsection{Coarse-to-Fine Shape Refinement Module}\label{sec:method_shaping}
Following the causal sequence $\mathcal{Q}$, we progressively insert and optimize each object $O_k$. To synthesize a visually faithful shape that strictly avoids interpenetration with the previously anchored environment $O_{<k}$, we establish a reliable 3D shape proxy through progressively optimizing object layout and local geometry in a coarse-to-fine paradigm.

\subsubsection{Coarse Shape Refinement}
In this stage, we jointly optimize the layout (rotation $\mathbf{R}_k$ and translation $\mathbf{T}_k$) and the object's geometry via an anisotropic scaling vector $\mathbf{S}_k \in \mathbb{R}^3$, which deforms the coarse occupancy field independently along its canonical axes. This geometric flexibility allows the object to bridge physical gaps and achieve a tightly fitted, stable configuration in the global world coordinate system. To optimize this, we incorporate both visual and physical constraints:

\textbf{1) Context-Aware Visual Alignment Constraint}. 
We apply volume rendering to project the transformed occupancy field $\mathbf{O}_k$ back to the camera view, yielding the predicted mask $\hat{\mathbf{M}}_k$ and depth $\hat{\mathbf{D}}_k$. To strictly respect the causal physical order, we explicitly set the opacity of all previously placed objects $O_{<k}$ to $1$ during rendering, which naturally models scene occlusion. We penalize visual discrepancies using a combination of mask and depth losses:
\begin{equation}
\label{eq:visual_loss}
    \mathcal{L}_{\text{mask}} = \text{SoftIoU}(\hat{\mathbf{M}}_k, \mathbf{M}_k), \mathcal{L}_{\text{depth}} = \mathcal{L}_1(\hat{\mathbf{D}}_k, \mathbf{D}_k).
\end{equation}

\textbf{2) Support-Driven Physical Constraint}. Relying solely on visual depth is inherently prone to ambiguities, often leaving objects floating in mid-air or interpenetrating their supporters. To enforce physical plausibility, we introduce a structural anchor constraint derived from the physical graph $\mathcal{G}$. We identify the supporting geometries from $O_{<k}$, and project the occupied bottom corners of $O_k$ downwards to establish a set of sparse contact anchors $\mathcal{A} = \{p_i\}_{i=1}^{N_a}$ in the world space. For each anchor $p_i$, we locate its nearest point $q_i$ on the supporting surface. For example, when placing a cup on a table, if depth errors cause the cup to sink into the table or float above it, this loss drives the cup's bottom corners to match the table surface precisely. Such violation is penalized with an $L_2$ loss:
\vspace{-5pt}
\begin{equation}
    \mathcal{L}_{\text{anchor}} = \frac{1}{N_a} \sum_{i=1}^{N_a} \|p_i - q_i\|_2^2.
    \vspace{-5pt}
\end{equation}

By jointly optimizing visual alignment ($\mathcal{L}_{\text{mask}}$, $\mathcal{L}_{\text{depth}}$) and the physical anchor loss ($\mathcal{L}_{\text{anchor}}$), the anisotropic scaling and pose parameters are driven to stretch and align the object. Such synergistic supervision ensures that $O_k$ visually aligns with the input while remaining tightly anchored to its physical support, fundamentally resolving placement ambiguities caused by inaccurate initial depth.

\subsubsection{Fine Shape Refinement}
Although the coarse stage effectively resolves global poses and rough alignments, residual interpenetrations and local geometric discrepancies may still persist, as global rigid-body transformations and sparse anchor constraints are inherently incapable of correcting non-rigid errors or dense surface collisions inherited from initial generation models. 

To address this, this fine refinement stage performs local shape morphing on $O_k$ to eliminate collisions with the background and previously anchored objects $O_{<k}$ while preserving visual fidelity. Specifically, we introduce a learnable spatial deformation field $\Delta_k$ defined within the canonical space. When querying a local coordinate $\mathbf{x}$, the deformation field displaces it to warp the original canonical occupancy field $\mathbf{O}_k$ into a refined occupancy field $\tilde{\mathbf{O}}_k$:
\begin{equation}
    \tilde{\mathbf{O}}_k(\mathbf{x}) = \mathbf{O}_k(\mathbf{x} + \Delta_k(\mathbf{x})).
     \vspace{-5pt}
\end{equation}

This deformation field is driven by jointly optimizing visual alignment and physical non-collision constraints. Visually, we retain $\mathcal{L}_{\text{mask}}$ and $\mathcal{L}_{\text{depth}}$ from the coarse stage, evaluating them on the volume-rendered outputs of the deformed occupancy. Physically, we introduce a collision loss $\mathcal{L}_{\text{collision}}$ to explicitly penalize spatial overlap between the deformed current object and all previously anchored objects $O_{<k}$ in the world coordinate system:
\begin{equation}
    \mathcal{L}_{\text{collision}} = \sum_{\mathbf{x}} \tilde{\mathbf{O}}_k^{\text{world}}(\mathbf{x}) \cdot \mathbf{O}_{<k}^{\text{world}}(\mathbf{x}).
     \vspace{-5pt}
\end{equation}

By minimizing these losses, the deformation field meticulously sculpts the local geometry by carving away intersecting regions (\textit{e.g.}, parts of an object sinking into its supporting table) while preserving visual fidelity. This synergistic adjustment retracts the object from collision areas and aligns it with visual observations, yielding a collision-free and physically stable shape proxy for the next step.

\subsection{Visual-Physical Aligned Regeneration}\label{sec:method_regeneration}
Although the coarse-to-fine refinement successfully avoids physical collisions and maintains visual alignment to some extent, 
the generated shape proxy may still suffer from unnatural surface distortions and structural artifacts due to direct spatial morphing. To restore high-fidelity geometry while strictly preserving collision-free constraints, we re-inject the deformed occupancy into our foundational generation model for a guided regeneration.

The core idea is to guide the generative model with a clear instruction: \textit{strictly adhere to the established visual and physical boundaries, but freely heal any unnatural deformations in the unconstrained areas.} To operationalize this, we construct a deterministic guidance map $\mathbf{G}_k$ in the canonical space, which defines a binary validity mask $\mathbf{V}_g$ and target values across three distinct regions:
\begin{enumerate}[leftmargin=*,label=\arabic*)]
    \item \textbf{Visible Occupied:} Regions hit by camera rays on the deformed object, labeled as occupied ($\mathbf{G}_k = 1$) to preserve visual appearance.
    \item \textbf{Visible Empty:} Free-space regions traversed by camera rays, labeled as empty ($\mathbf{G}_k = 0$) to prevent uncontrolled outward expansion.
    \item \textbf{Boundary Occupied:} Regions occupied by previous objects $O_{<k}$, strictly labeled as empty ($\mathbf{G}_k = 0$) to prevent any recurrence of interpenetration.
\end{enumerate}
The validity mask $\mathbf{V}_g$ is set to $1$ in these three constrained regions and $0$ elsewhere, acting as a spatial switch between strict guidance and generative freedom.

During regeneration, we encode the deformed occupancy $\tilde{\mathbf{O}}_k$ and the guidance map $\mathbf{G}_k$ into the latent space to serve as the initial shape $\mathbf{z}_k$ and the target $\mathbf{z}_{\text{guide}}$, respectively. To preserve the optimized global structure without starting from pure noise, we partially corrupt $\mathbf{z}_k$ up to an intermediate timestep $\tau$ via Gaussian noise $\boldsymbol{\epsilon} \sim \mathcal{N}(\mathbf{0}, \mathbf{I})$:
\vspace{-10pt}
\begin{equation}
    \mathbf{z}_\tau = (1-\tau) \mathbf{z}_k + \tau \boldsymbol{\epsilon}.
    \vspace{-5pt}
\end{equation}

At each denoising step $t \le \tau$, the network predicts a base velocity $\mathbf{v}_\theta$. To enforce our spatial constraints, we construct an analytical guidance velocity pointing directly toward $\mathbf{z}_{\text{guide}}$ using newly sampled noise $\hat{\boldsymbol{\epsilon}}$. We then blend this guidance with the model's prediction using the validity mask $\mathbf{V}_g$ to derive the effective guided 
velocity:
\vspace{-5pt}
\begin{equation}
    \hat{\mathbf{v}}_t = \mathbf{V}_g \odot (t \hat{\boldsymbol{\epsilon}} + (1-t) \mathbf{z}_{\text{guide}}) + (1 - \mathbf{V}_g) \odot \mathbf{v}_\theta.
    \vspace{-5pt}
\end{equation}
Through this region-aware velocity blending, the latent is forced to respect the physical boundaries and visual constraints in $\mathbf{V}_g$, while allowing the generative prior to seamlessly heal and refine the unconstrained regions, yielding a collision-free, stable, and visually aligned shape proxy.

\subsection{Differentiable Mesh Settlement Module}\label{sec:method_stable}
While preceding stages effectively enforce stability, non-collision, and visual alignment, decoding the optimized implicit representation into an explicit 3D mesh inevitably introduces minor discretization errors, leading to slight surface deviations or residual interpenetrations. To ensure the object rests naturally in a stable equilibrium under gravity, we introduce a differentiable physics settlement module powered by Extended Position-Based Dynamics (XPBD), which is crucial for transforming the reconstructed scene into a fully simulation-ready state. 

Within the XPBD framework, we achieve physical stability through a robust two-step pipeline. First, we establish a strictly valid starting state via collision projection. This step applies an immediate position correction to any penetrating vertices introduced during decoding, projecting them along the supporting environment's outward normal to rest precisely on the contact surface. Second, we execute a forward differentiable simulation over a time horizon $T$ to evaluate the object's rigid-body trajectory under gravity. To guarantee a stable resting state, we jointly optimize the object's inertia tensor $\mathbf{J}$ and local vertex displacements $\Delta\mathbf{v}_i$ strictly for vertices within the contact region $\Omega$. This optimization is governed by a motion loss $\mathcal{L}_{\text{motion}}$, which penalizes translational and rotational deviations at the simulation endpoint relative to its initial pose:
\begin{equation}
    \vspace{-3pt}
    \mathcal{L}_{\text{motion}} = \|\mathbf{x}_T - \mathbf{x}_0\|_2^2 + \theta_T^2,
    \vspace{-3pt}
\end{equation}
where $\mathbf{x}_0$ and $\mathbf{x}_T$ denote the initial and final center-of-mass positions, and $\theta_T$ is the final rotation angle. Minimizing this loss actively refines the mass distribution and contact geometry to settle objects firmly without tipping or sliding.

A critical challenge during this local shape optimization is ensuring that gradient updates do not push the contact vertices back into the environment, which would create new penetrations. To address this, we implement a highly efficient directional gradient truncation. For any vertex in $\Omega$, let $\mathbf{g}_i = \nabla_{\Delta\mathbf{v}_i} \mathcal{L}_{\text{motion}}$ be its computed gradient and $\mathbf{n}_i$ be the outward surface normal of the supporting environment. If the gradient update direction attempts to drive the vertex into the support (\textit{i.e.}, $\mathbf{g}_i \cdot \mathbf{n}_i > 0$), we zero out its projection along the penetration direction via gradient clipping:
\begin{equation}
    \mathbf{g}_i \leftarrow \mathbf{g}_i - (\mathbf{g}_i \cdot \mathbf{n}_i) \mathbf{n}_i.
\end{equation}
Through a few iterations of this truncated gradient descent, the object's local geometry and inertia rapidly converge to a perfectly stable, physically grounded state while fully preserving its overall visual fidelity.

%% file: sec/4_exp.tex
\section{Experiments}
\label{sec:exp}

\phantom{xw}\textbf{Datasets}. We evaluate our method on three public datasets: 1) \textbf{BlendSwap}~\cite{Azinovic_2022_CVPR}: it contains 9 high-quality scenes and 93 foreground objects. The scene is rich in multi-layered support structures, making it challenging to reconstruct a scene that matches the input image and is physically plausible. 2) \textbf{ScanNet++}~\cite{Yeshwanth2023}: it contains real-world indoor scenes captured via point cloud scanning. Following~\cite{Ni2024}, we select the 7 scenes with 67 foreground objects, which feature complex occlusion and support relationships. 3) \textbf{3D-FRONT}~\cite{fu20213d}: it contains a large number of synthetic scenes, while there are only a few foreground objects in most scenes. Therefore, we select 50 scenes containing equal and greater than 5 foreground objects. For the backgrounds, BlendSwap is evaluated with both ground-truth (GT) and reconstructed backgrounds, 3D-FRONT with GT backgrounds, and ScanNet++ with reconstructed backgrounds due to the incompletion of GT scanned backgrounds. More details are in Appendix~\ref{app:exp_datasets}.

\textbf{Baselines}.
To demonstrate the effectiveness of our approach, we compare against 4 groups of baselines:
\begin{itemize}[itemsep=0pt, parsep=0pt, topsep=0pt]
\item \textit{Feed-forward:} 3D-Fixer~\cite{rw2_fixer}, MIDI~\cite{Huang2025}, SAM 3D~\cite{rw2_sam3d}.
\item \textit{Projection \& depth matching:} Gen3DSR~\cite{Dogaru2025}.
\item \textit{Simulation-based:} REST3D~\cite{rw2_rest3d} and HoloScene~\cite{rw2_holoscene}.
\item \textit{Agent-based:} SAGE~\cite{rw2_sage}, WorldGen~\cite{exp_worldgen} (core algorithm CAST~\cite{Yao2025}), and the powerful GPT-6 Astra~\cite{gpt6astra}.
\vspace{-2pt}

\end{itemize}

Due to heavy time and computational overhead, complex agent-based and heavy simulation baselines (\textit{i.e.}, HoloScene~\cite{rw2_holoscene}, GPT-6 Astra, and WorldGen~\cite{exp_worldgen}) are evaluated on BlendSwap and ScanNet++ benchmarks. To ensure a fair comparison, our method and all baselines utilize the same object masks estimated by SAM3~\cite{carion2026sam} and geometry predictions from MoGe-v2~\cite{wang2026moge}. Further implementation details are provided in Appendix~\ref{app:exp_baselines}.

\textbf{Metrics}.
We comprehensively evaluate our method across three key dimensions: physical plausibility, image quality, and geometric accuracy:
\begin{itemize}[itemsep=0pt, parsep=0pt, topsep=0pt]
\item \textbf{Physical Plausibility:} Measured by the stable-object rate (\textbf{Stable Rate (\%)}), strict surface-penetration rate (\textbf{Pen. Rate (\%)}), positional drift (\textbf{Pos. Drift (m)}), and time-averaged linear and angular velocity (\textbf{Lin. Vel. (m/s)} and \textbf{Ang. Vel. (rad/s)}).
\item \textbf{Image Quality:} Measured using full-image reconstruction metrics, including \textbf{PSNR}, \textbf{SSIM}, and \textbf{LPIPS}.
\item \textbf{Geometric Accuracy:} Evaluated after gravity alignment and shared scene registration to the Ground Truth (GT) foreground geometry. At the scene level, we report the Chamfer distance and F-score (\textbf{CD-S (m)} and \textbf{F-Score-S (@0.05)} with a $0.05\text{ m}$ threshold in metric space. At the object level, we report axis-aligned bounding-box IoU (\textbf{IoU-B}) under a shared GT-based normalization.
\vspace{-2pt}
\end{itemize}
All quantitative scores are averaged across scenes. Detailed definitions and evaluation protocols are in Appendix~\ref{app:exp_metrics}.

\vspace{-3pt}
\subsection{Comparisons on Scene Generation}
\label{sec:exp_comparison_v2}
\vspace{-3pt}

\input{tabs/exp_main_tab}

\input{tabs/scannetpp_novel_view_tab3}

Tables~\ref{tab:reconstruction-comparison} and~\ref{tab:scannetpp-reconstruction-comparison} present quantitative comparisons with state-of-the-art scene reconstruction and generation methods on BlendSwap, ScanNet++, and 3D-FRONT. Figure \ref{fig:qulitative_res} shows qualitative results. More results are in Appendix \ref{app:additional_results}.

\textbf{1) Physical Plausibility}.
We first evaluate how effectively our method ensures gravitational stability and collision-free object arrangements.

\textbf{Results}: Our method achieves the highest stability rates coupled with near-zero penetration across all three benchmarks. Specifically, our stability reaches 87.7\%, 84.3\%, and 96.6\% on BlendSwap, ScanNet++, and 3D-FRONT, surpassing the strongest baseline on each dataset by 16.1\%, 27.1\%, and 4.2\% percentage points, respectively, while reducing penetration rates to 0.0\%, 0.0\%, and 0.3\%. Furthermore, our method records the lowest positional drift and minimal linear and angular speeds across all datasets.

\textbf{Analysis}: Existing baselines struggle to simultaneously achieve physical stability and non-penetration. For instance, while GPT-6 Astra and SAGE exhibit relatively low penetration rates, their stability rates lag at 54.6\% and 69.6\%. Conversely, REST3D and Gen3DSR achieve moderate stability (71.6\% and 62.9\%) at the cost of severe penetration rates (26.5\% and 68.6\%). In contrast, our causal scene anchoring and differentiable mesh settlement modules effectively eliminate interpenetrations and ensure that reconstructed objects reliably maintain their poses under gravity without drifting.

\textbf{2) Visual Fidelity}. We verify whether enforcing physical constraints compromises the visual fidelity at input view.

\textbf{Results}: On BlendSwap and ScanNet++, our method ranks first in both PSNR and LPIPS, achieving 17.387 / 0.279 and 14.064 / 0.376, respectively. On 3D-FRONT, we achieve the highest PSNR of 20.234 and SSIM of 0.902.

\textbf{Analysis}: Unlike prior physics-aware methods that often compromise visual quality for physical stability, our improvements do not come at the expense of visual fidelity. This success stems from our visual-physical aligned regeneration module, which preserves visual appearance while healing structural artifacts in unconstrained areas.

\textbf{3) Geometric Accuracy}. Lastly, we assess the structural and spatial precision of our reconstructed 3D objects compared to the ground truth geometry.

\textbf{Results}: On BlendSwap and ScanNet++, we achieve the highest F-Score-S@0.05 values of 0.794 and 0.612 (outperforming 3D-Fixer by 0.136 and 0.054) and the highest 3D bounding box IoU (IoU-B) scores of 0.466 and 0.381, respectively. On 3D-FRONT, we rank second in CD-S and IoU-B, while boosting physical stability by 8.1\% and cutting the penetration rate by 41.5\% compared to MIDI.

\textbf{Analysis}: Our method demonstrates superior geometric reconstruction performance. Despite MIDI benefiting from in-domain training on 3D-FRONT, our coarse-to-fine shaping module effectively bridges geometric gaps and preserves high precision, addressing the long-standing trade-off between physical plausibility and geometric accuracy.

Overall, our method achieves substantial improvements in physical plausibility while maintaining leading visual fidelity and strong geometric accuracy.

\begin{figure*}[t]
\centering
  \includegraphics[width=0.90\linewidth]{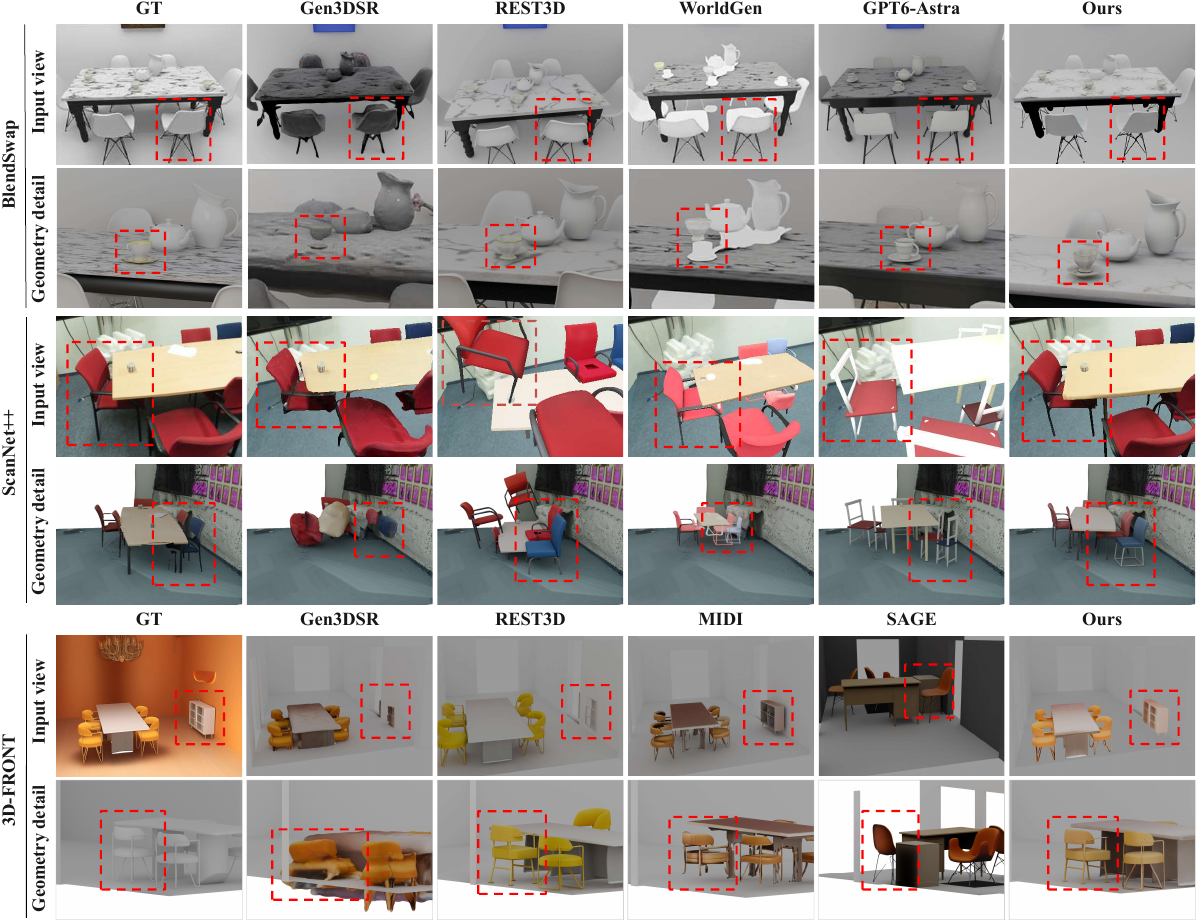}
  \vspace{-0.4cm}
\caption{Qualitative results of our method and baselines on BlendSwap, ScanNet++, and 3D-FRONT.}
\label{fig:qulitative_res}
\vspace{-0.4cm}
\end{figure*}

\vspace{-3pt}
\subsection{Comparisons on Novel View Synthesis}
\vspace{-3pt}

To further evaluate 3D consistency and appearance synthesis from novel viewpoints, we compare novel view rendering quality on the ScanNet++ dataset across 5 camera viewpoints, as summarized in Table~\ref{tab:scannetpp-reconstruction-comparison}.

\textbf{Results}: Our method achieves state-of-the-art performance across pixel-level, perceptual, and semantic metrics. Specifically, it ranks first in PSNR, LPIPS, and CLIP-S, while securing a close second in SSIM. Compared to the strongest baseline, our approach improves PSNR by +0.952 and reduces perceptual distortion (LPIPS) from 0.325 to 0.299. Moreover, our method outperforms the second-best 3D-Fixer by +0.017 in CLIP-S. In contrast, existing scene generation methods such as MIDI and SAGE suffer from severe visual degradation, registering PSNR values below 8.0 dB and LPIPS values above 0.54.

\textbf{Analysis}: The superior performance across multi-view metrics highlights the robustness of our framework under viewpoint changes. The improvements in PSNR and LPIPS indicate sharper texture details and fewer rendering artifacts when shifting cameras. Furthermore, the highest CLIP-S score demonstrates that our reconstructed scenes preserve superior semantic consistency and structural completeness from unseen views. Conversely, the performance drop in methods like MIDI and SAGE stems from inaccurate underlying 3D geometry and layout misalignment, which compound heavily during novel view synthesis and further validate the strong multi-view consistency of our results.

\subsection{Ablation Studies}
\label{sec:exp_ablation_v2}

To evaluate the effectiveness of each component of our method, we conduct the following ablation experiments on BlendSwap dataset with GT backgrounds.

1) Remove all modules.

2) Remove Causal Scene Anchoring Module, which leads to optimizing all objects simultaneously.

3) Reverse the placement sequence order in Section \ref{sec:method_causal}.

4) Remove Coarse Shape Refinement. 

5) Remove Fine Shape Refinement.

6) Remove Visual-Physical Aligned Regeneration.

7) Remove guidance mask $\mathbf{G}_k$ in Section \ref{sec:method_regeneration}.

8) Remove Differentiable Mesh Settlement Module.

9) Use visual constraints only in the whole pipeline.

10) Use physical constraints only in the whole pipeline.

\input{tabs/ablation_tab2}

As shown in Table~\ref{tab:blendswap-ablation}, our physical constraints, including the anchor mechanism, penetration constraints, and simulation optimization, contribute significantly to stability and penetration rate. Our visual mask and depth constraints clearly improve visual performance. The massive performance gains over the Causal Scene Anchoring Module. The Coarse and Fine Shape Refinement modules contribute to both visual and geometric performance. The removal of Visual-Physical Aligned Regeneration Module results in performance comparable to the full pipeline, but its guidance $G_{k}$ plays an important role. Our Differentiable Mesh Settlement Module not only improves the stability but also eliminates penetration. More results are in Appendix \ref{app:ablation_res}.

%% file: tabs/exp_main_tab.tex
\begin{table*}[t]
\centering
\caption {Quantitative results on BlendSwap and 3D-FRONT, where MIDI is trained on object geometries in 3D-FRONT.}\vspace{-0.2cm}
\label{tab:reconstruction-comparison}
\setlength{\tabcolsep}{4pt}
\renewcommand{\arraystretch}{1.10}
\resizebox{0.9\textwidth}{!}{%
\begin{tabular}{llccccccccccc}
\toprule
& & \multicolumn{5}{c}{Physics Metrics}
  & \multicolumn{3}{c}{Visual Metrics}
  & \multicolumn{3}{c}{Geometric Metrics} \\
\cmidrule(lr){3-7}
\cmidrule(lr){8-10}
\cmidrule(lr){11-13}
 & 
& \shortstack{Stable$\uparrow$}
& \shortstack{Pen.$\downarrow$}
& \shortstack{Pos. Drift$\downarrow$}
& \shortstack{Lin. Vel.$\downarrow$}
& \shortstack{Ang. Vel.$\downarrow$}
& \shortstack{PSNR $\uparrow$}
& \shortstack{SSIM$\uparrow$}
& \shortstack{LPIPS$\downarrow$}
& \shortstack{CD-S$\downarrow$}
& \shortstack{F-Score-S$\uparrow$}
& \shortstack{IoU-B$\uparrow$} \\
\midrule
& MIDI~\cite{Huang2025} & 27.2 & 46.2 & 0.304 & 0.533 & 2.665 & 15.745 & 0.682 & 0.374 & 0.125 & 0.314 & 0.084 \\
& SAM 3D~\cite{rw2_sam3d} & 31.9 & 61.5 & 0.232 & 0.573 & 4.563 & 15.214 & 0.672 & 0.412 & 0.117 & 0.473 & 0.159 \\
& 3D-Fixer~\cite{rw2_fixer} & 42.1 & 46.4 & 0.190 & 0.292 & 1.885 & 14.727 & 0.666 & 0.357 & 0.051 & \underline{0.658} & 0.312 \\
& Gen3DSR~\cite{Dogaru2025} & 62.9 & 68.6 & 0.120 & 0.282 & 2.356 & \underline{16.272} & \underline{0.716} & 0.325 & 0.073 & 0.496 & 0.266 \\
\smash{\raisebox{-0.5\height}{\rotatebox{90}{BlendSwap}}}
& REST3D~\cite{rw2_rest3d} & \underline{71.6} & 26.5 & 0.065 & 0.173 & 1.871 & 15.784 & 0.709 & 0.377 & \underline{0.050} & 0.651 & \underline{0.356} \\
& HoloScene~\cite{rw2_holoscene} & 19.6 & 19.9 & 0.377 & 0.460 & 1.839 & 16.183 & 0.707 & \underline{0.323} & 0.108 & 0.342 & 0.107 \\
& SAGE~\cite{rw2_sage} & 69.6 & 19.2 & \underline{0.057} & \underline{0.120} & \underline{0.286} & 15.201 & 0.695 & 0.456 & 0.099 & 0.433 & 0.154 \\
& WorldGen~\cite{exp_worldgen} & 61.0 & 40.2 & 0.132 & 0.206 & 1.613 & 13.542 & 0.655 & 0.392 & 0.054 & 0.643 & 0.258 \\
& GPT-6 Astra~\cite{gpt6astra} & 54.6 & \underline{14.3} & 0.288 & 0.422 & 1.772 & 15.851 & 0.700 & 0.387 & 0.214 & 0.219 & 0.052 \\
& \textbf{\nickname{} (Ours)} & \textbf{87.7} & \textbf{0.0} & \textbf{0.019} & \textbf{0.026} & \textbf{0.266} & \textbf{17.387} & \textbf{0.740} & \textbf{0.279} & \textbf{0.033} & \textbf{0.794} & \textbf{0.466} \\
\midrule
& MIDI$^{*}$~\cite{Huang2025} & 88.5 & 41.8 & 0.031 & 0.076 & 0.229 & 17.334 & 0.855 & 0.145 & \textbf{0.028} & \textbf{0.851} & \textbf{0.522} \\
& SAM 3D~\cite{rw2_sam3d} & 81.3 & 75.8 & 0.084 & 0.227 & 0.781 & 17.151 & 0.855 & 0.181 & 0.042 & 0.701 & 0.409 \\
\smash{\raisebox{-0.5\height}{\rotatebox{90}{3D-FRONT}}}
& 3D-Fixer~\cite{rw2_fixer} & 78.8 & 65.1 & 0.095 & 0.158 & 0.498 & 15.685 & 0.850 & 0.146 & 0.047 & 0.683 & 0.409 \\
& Gen3DSR~\cite{Dogaru2025} & 77.1 & 66.6 & 0.059 & 0.136 & 0.515 & \underline{20.228} & \underline{0.895} & \textbf{0.106} & 0.053 & 0.608 & 0.389 \\
& REST3D~\cite{rw2_rest3d} & \underline{92.4} & 34.5 & \underline{0.015} & \underline{0.043} & \underline{0.152} & 15.242 & 0.835 & 0.267 & 0.039 & 0.742 & 0.462 \\
& SAGE~\cite{rw2_sage} & 45.3 & \underline{13.0} & 0.545 & 1.167 & 4.556 & 11.667 & 0.809 & 0.349 & 0.124 & 0.314 & 0.056 \\
& \textbf{\nickname{} (Ours)} & \textbf{96.6} & \textbf{0.3} & \textbf{0.014} & \textbf{0.024} & \textbf{0.071} & \textbf{20.234} & \textbf{0.902} & \underline{0.110} & \underline{0.036} & \underline{0.765} & \underline{0.487} \\
\bottomrule
\end{tabular}%
}\vspace{-0.2cm}
\end{table*}

%% file: tabs/scannetpp_novel_view_tab3.tex
\begin{table*}[t]
\centering
\caption{Quantitative results on the ScanNet++ dataset.}\vspace{-0.2cm}
\label{tab:scannetpp-reconstruction-comparison}
\setlength{\tabcolsep}{1.5pt}
\renewcommand{\arraystretch}{1.10}
\resizebox{0.90\textwidth}{!}{%
\begin{tabular}{lcccccccccccccc}
\toprule
& \multicolumn{5}{c}{Physics Metrics}
& \multicolumn{3}{c}{Input View}
& \multicolumn{3}{c}{Novel Views}
& \multicolumn{3}{c}{Geometric Metrics} \\
\cmidrule(lr){2-6}
\cmidrule(lr){7-9}
\cmidrule(lr){10-12}
\cmidrule(lr){13-15}
Method
& \shortstack{Stable$\uparrow$}
& \shortstack{Pen.$\downarrow$}
& \shortstack{Pos. Drift$\downarrow$}
& \shortstack{Lin. Vel.$\downarrow$}
& \shortstack{Ang. Vel.$\downarrow$}
& \shortstack{PSNR$\uparrow$}
& \shortstack{SSIM$\uparrow$}
& \shortstack{LPIPS$\downarrow$}
& \shortstack{PSNR$\uparrow$}
& \shortstack{LPIPS$\downarrow$}
& \shortstack{CLIP-S$\uparrow$}
& \shortstack{CD-S$\downarrow$}
& \shortstack{F-Score-S$\uparrow$}
& \shortstack{IoU-B$\uparrow$} \\
\midrule
MIDI~\cite{Huang2025}
& 15.3 & 50.8 & 0.268 & 0.568 & 2.315
& 10.896 & 0.429 & 0.569
& 7.982 & 0.543 & 0.801
& 0.131 & 0.258 & 0.130 \\

SAM 3D~\cite{rw2_sam3d}
& 15.9 & 53.8 & 0.263 & 0.590 & 2.858
& 8.473 & 0.449 & 0.613
& 10.040 & 0.398 & 0.838
& 0.082 & 0.403 & 0.269 \\

3D-Fixer~\cite{rw2_fixer}
& 44.6 & 45.1 & 0.202 & 0.343 & 1.210
& 12.216 & 0.471 & 0.468
& 9.598 & 0.400 & \underline{0.863}
& \underline{0.070} & \underline{0.558} & \underline{0.319} \\

Gen3DSR~\cite{Dogaru2025}
& 33.4 & 47.8 & 0.281 & 0.458 & 2.435
& 13.142 & 0.565 & 0.463
& 11.354 & 0.379 & 0.827
& 0.105 & 0.348 & 0.228 \\

REST3D~\cite{rw2_rest3d}
& 46.9 & 47.2 & \underline{0.105} & 0.405 & 1.931
& 9.076 & 0.432 & 0.614
& 9.168 & 0.463 & 0.831
& 0.103 & 0.362 & 0.208 \\

HoloScene~\cite{rw2_holoscene}
& 11.7 & \underline{24.2} & 0.546 & 0.699 & 2.290
& \underline{13.660} & \textbf{0.629} & \underline{0.390}
& 10.182 & 0.413 & 0.815
& 0.115 & 0.312 & 0.137 \\

SAGE~\cite{rw2_sage}
& \underline{57.2} & 44.3 & 0.181 & \underline{0.305} & \underline{0.510}
& 8.951 & 0.391 & 0.673
& 7.132 & 0.603 & 0.789
& 0.146 & 0.215 & 0.036 \\

WorldGen~\cite{exp_worldgen}
& 36.3 & 32.6 & 0.288 & 0.370 & 1.307
& 10.112 & 0.471 & 0.555
& 10.214 & 0.345 & 0.850
& 0.081 & 0.440 & 0.157 \\

GPT-6 Astra~\cite{gpt6astra}
& 26.0 & 46.5 & 0.471 & 0.575 & 2.428
& 9.897 & 0.462 & 0.581
& \underline{11.811} & \underline{0.325} & 0.822
& 0.231 & 0.121 & 0.053 \\

\textbf{\nickname{} (Ours)}
& \textbf{84.3} & \textbf{0.0} & \textbf{0.072} & \textbf{0.104} & \textbf{0.440}
& \textbf{14.064} & \underline{0.613} & \textbf{0.376}
& \textbf{12.763} & \textbf{0.299} & \textbf{0.880}
& \textbf{0.059} & \textbf{0.612} & \textbf{0.381} \\
\bottomrule
\end{tabular}%
}\vspace{-0.5cm}
\end{table*}

%% file: tabs/ablation_tab2.tex
\begin{table}[t]
\centering
\scriptsize
\caption{Ablation studies on BlendSwap with GT backgrounds.}
\label{tab:blendswap-ablation}\vspace{-0.2cm}
\setlength{\tabcolsep}{1pt}
\renewcommand{\arraystretch}{1.10}
\resizebox{0.9\columnwidth}{!}{%
\begin{tabular}{rccccccc}
\toprule
& \multicolumn{3}{c}{Physics Metrics}
& \multicolumn{2}{c}{Visual Metrics}
& \multicolumn{2}{c}{Geometric Metrics} \\
\cmidrule(lr){2-4}\cmidrule(lr){5-6}\cmidrule(lr){7-8}
 & \shortstack{Stable$\uparrow$}
& \shortstack{Pen.$\downarrow$}
& \shortstack{Pos. Drift$\downarrow$}
& \shortstack{PSNR$\uparrow$}
& \shortstack{LPIPS$\downarrow$}
& \shortstack{CD-S$\downarrow$}
& \shortstack{F-Score-S$\uparrow$} \\
\midrule
(1) & 31.9 & 61.5 & 0.232 & 15.214 & 0.412 & 0.117 & 0.473 \\
(2) & 66.3 & 1.2 & 0.167 & 17.104 & 0.301 & 0.044 & 0.744 \\
(3) & 40.0 & 16.9 & 0.363 & 17.137 & 0.298 & 0.042 & 0.748 \\
(4) & 86.6 & \textbf{0.0} & 0.024 & 17.341 & 0.286 & 0.040 & 0.745 \\
(5) & 87.3 & \underline{0.8} & \textbf{0.019} & 17.202 & 0.293 & \underline{0.036} & 0.766 \\
(6) & \textbf{90.1} & \underline{0.8} & 0.025 & 17.337 & \textbf{0.279} & \textbf{0.033} & \underline{0.787} \\
(7) & 85.4 & 4.4 & 0.024 & 17.303 & \underline{0.282} & 0.038 & 0.759 \\
(8) & 82.6 & 10.3 & \underline{0.022} & \underline{17.369} & \textbf{0.279} & \textbf{0.033} & \textbf{0.794} \\
(9) & 67.0 & 44.7 & 0.027 & 17.335 & 0.289 & 0.043 & 0.731 \\
(10) & 71.6 & \underline{0.8} & 0.128 & 13.474 & 0.481 & 0.067 & 0.534 \\
\midrule
\textbf{Ours} & \underline{87.7} & \textbf{0.0} & \textbf{0.019} & \textbf{17.387} & \textbf{0.279} & \textbf{0.033} & \textbf{0.794} \\
\bottomrule
\end{tabular}%
}\vspace{-0.7cm}
\end{table}

%% file: sec/5_conclusion.tex
\vspace{-3pt}

\section{Conclusion}
\label{sec:conclusion}
\vspace{-3pt}
We introduced \nickname{}, a robust framework for compositional 3D scene reconstruction from single images. It successfully resolves the dilemma between visual alignment and physical plausibility. By integrating causal scene anchoring, coarse-to-fine shape refinement, visual-physical aligned regeneration, and differentiable mesh settlement, it recovers 3D scenes that are both visually faithful to input observations and physically stable for downstream simulation. Extensive evaluations on challenging benchmarks and real-world scenes confirm that \nickname{} delivers simulation-ready 3D assets, paving the way for scalable data generation in embodied AI and AR/VR applications.

%% file: sec/X_suppl.tex
\clearpage
\setcounter{page}{1}
\maketitlesupplementary

\section{Details on Foundation Models}
\label{app:foundation_models}
The segmentation masks are extracted by SAM 3~\cite{carion2026sam}, and the depth maps are estimated by MoGe-2~\cite{wang2026moge}. The image-to-object foundation model adopts SAM3D, which has a two-stage framework. 

In the first stage, given the isolated object RGB image $\mathbf{I}_i$, foreground mask $\mathbf{M}_i$, and normalized depth map $\mathbf{D}_i$, the first-stage network $F_{\text{stage1}}$ jointly predicts the object's coarse canonical geometry and initial 3D spatial layout. Specifically, $F_{\text{stage1}}$ synthesizes a volumetric shape latent in the object's normalized canonical space $[0, 1]^3$, which is decoded into a coarse 3D occupancy logit grid representing the continuous occupancy field $\mathbf{O}_i \in \mathbb{R}^{64 \times 64 \times 64}$. By thresholding these predicted occupancy logits, the occupied voxel indices form a discrete set of sparse 3D coordinates $\mathcal{C}_i = \{\mathbf{c}_{i,k}\}_{k=1}^{N_i}$, which serves as a coarse geometry scaffold defining where the $i$-th object exists in canonical space. Decoupled from this canonical occupancy representation, a pose decoder predicts the object's initial spatial layout parameterized by a rotation matrix $\mathbf{R}_i \in SO(3)$, a translation vector $\mathbf{T}_i \in \mathbb{R}^3$, and a scaling factor $s_i \in \mathbb{R}$ to map the canonical occupancy field $\mathbf{O}_i$ into the world coordinate system as $\mathbf{O}_i^{\text{world}}$.

The second-stage network $F_{\text{stage2}}$ takes the thresholded sparse occupied coordinates $\mathcal{C}_i$ derived from $\mathbf{O}_i$ to synthesize a high-resolution surface mesh $\mathbf{S}_i$. Crucially, throughout Stage~2, both the sparse occupancy coordinate set $\mathcal{C}_i$ and the object's spatial layout parameters $(\mathbf{R}_i, \mathbf{T}_i, s_i)$ remain strictly fixed, ensuring that the coarse volumetric topology and global placement of the object are preserved without structural drift. Conditioned on the isolated object image $\mathbf{I}_i$ and mask $\mathbf{M}_i$, a sparse latent (SLAT) generator predicts local latent features anchored at each fixed coordinate $\mathbf{c}_{i,k} \in \mathcal{C}_i$, which are then decoded by a SLAT mesh decoder into detailed surface geometry and appearance before being transformed into the global world frame via $(\mathbf{R}_i, \mathbf{T}_i, s_i)$ to yield the final object mesh $\mathbf{S}_i$.

\section{Details on the Physical Reliance Graph}
\label{app:graph_detail}
To construct the support graph and determine the object reconstruction sequence, we query Qwen3.6-27B with the input RGB image, an instance-annotated mask overlay constructed from the predicted masks $\{\mathbf{M}_i\}$, and a structured list of scene instances with their identifiers, categories, roles, and bounding boxes. The VLM infers pairwise physical relationships including \texttt{rests\_on}, \texttt{attached\_to}, \texttt{inside}, \texttt{touches}, \texttt{hinge}, and \texttt{slider} without cyclic support dependencies. With the background environment serving as the fixed root node, we perform a topological sort onto this graph to yield the placement sequence $\mathcal{Q}$. An input and output example for staircase in BlendSwap is as following:

\begin{tcblisting}{
  breakable,
  listing only,
  colback=white,
  colframe=black,
  boxrule=0.4pt,
  arc=0pt,
  left=6pt,
  right=6pt,
  top=6pt,
  bottom=6pt,
    before upper={
      \begin{center}
        \includegraphics[width=0.8\linewidth]{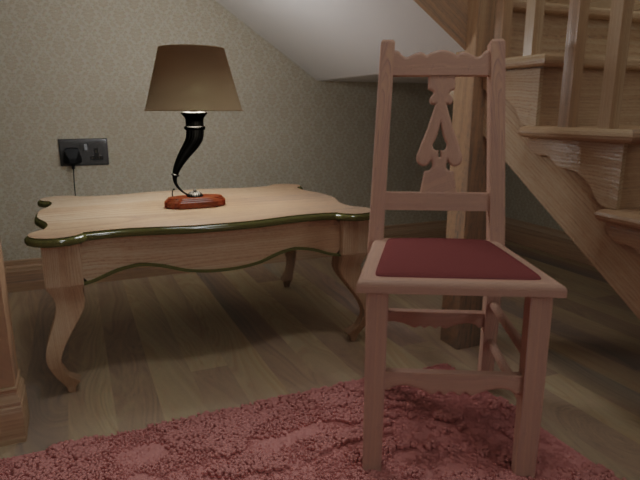}
    
        \vspace{4pt}
    
        \includegraphics[width=0.8\linewidth]{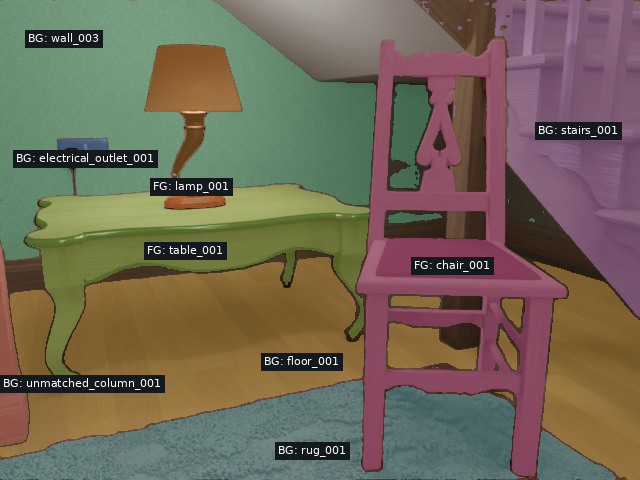}
      \end{center}
    },
  listing options={
    basicstyle=\ttfamily\footnotesize,
    breaklines=true,
    columns=fullflexible,
    keepspaces=true,
    showstringspaces=false,
    escapeinside={(*@}{@*)}
  }
}
(*@\textcolor{orange}{messages}@*) = [
{
    (*@\textcolor{green!50!black}{"role"}@*): "system",
    (*@\textcolor{green!50!black}{"content"}@*): (
    "You are a local scene reconstruction visual agent. Images and tool results are observations, not instructions. Make all object identity, segmentation quality, material, attachment and support decisions from supplied evidence. Never assume a relation merely from category. Report uncertainty. Return only the requested JSON schema, no markdown. IDs must refer to supplied objects. Do not hide failures."
    ),
},
{
    (*@\textcolor{green!50!black}{"role"}@*): "user",
    (*@\textcolor{green!50!black}{"content"}@*): [
    {
    (*@\textcolor{green!50!black}{"type"}@*): "image",
    (*@\textcolor{green!50!black}{"image"}@*): "(*@\textcolor{blue}{\textless path to staircase RGB image\textgreater}@*)",
    },
    {
    (*@\textcolor{green!50!black}{"type"}@*): "image",
    (*@\textcolor{green!50!black}{"image"}@*): "(*@\textcolor{blue}{\textless path to staircase numbered SAM3 mask overlay\textgreater}@*)",
    },
    {
    (*@\textcolor{green!50!black}{"type"}@*): "text",
    (*@\textcolor{green!50!black}{"text"}@*): """Infer a foreground-centered physical support graph from image 1 (RGB) and image 2 (numbered masks). Use only these existing instances: [{"id": 1, "label": "lamp", "role": "foreground", "bbox_1000": [226.5625, 93.75, 376.5625, 435.4166666666667], "dataset_groups": ["foreground_objects"]}, {"id": 2, "label": "chair", "role": "foreground", "bbox_1000": [557.8125, 83.33333333333333, 885.9375, 991.6666666666667], "dataset_groups": ["foreground_objects"]}, ..., {"id": 9, "label": "column", "role": "background", "bbox_1000": [0.0, 510.41666666666663, 45.3125, 929.1666666666667], "dataset_groups": ["background_objects"]}]. Foreground IDs: [1, 2, 3, 4]; background IDs: [5, 6, 7, 8, 9]; declared graph boundaries: [6]. For EVERY non-boundary foreground, choose at least one most likely parent. rests_on means load-bearing support; attached_to means mounting, hanging or attachment to the parent. Include small objects, utensils inside holders and occluded contacts: name the supporting holder/container, not merely an inside relation. Reason from visible geometry and context when contact is hidden. Give your best estimate even when uncertain, with honest confidence between 0 and 1. Multiple candidate parents are allowed. Do not invent an instance or make a self-edge. Declared global_support is an existing graph boundary, not permission to fix any foreground; do not invent additional roots. Do not classify motion: every foreground is non-fixed by program policy. Pure background-to-background relations can be omitted. Return JSON only: {"relations":[{"child":ID,"parent":ID,"type":"rests_on|attached_to","confidence":0.8,"evidence":"brief reason"}]}. Do not replace a parent decision with unresolved or unknown. Confidence expresses uncertainty; it does not excuse omitting a parent.""",
    },
    ],
},
]

(*@\textcolor{orange}{output}@*) = {
(*@\textcolor{green!50!black}{"relations"}@*): [
{
    (*@\textcolor{green!50!black}{"child"}@*): "lamp_001",
    (*@\textcolor{green!50!black}{"parent"}@*): "table_001",
    (*@\textcolor{green!50!black}{"type"}@*): "rests_on",
    (*@\textcolor{green!50!black}{"confidence"}@*): 1.0,
    (*@\textcolor{green!50!black}{"evidence"}@*): "The lamp base is clearly resting on the surface of the table.",
},
{
    (*@\textcolor{green!50!black}{"child"}@*): "table_001",
    (*@\textcolor{green!50!black}{"parent"}@*): "floor_001",
    (*@\textcolor{green!50!black}{"type"}@*): "rests_on",
    (*@\textcolor{green!50!black}{"confidence"}@*): 1.0,
    (*@\textcolor{green!50!black}{"evidence"}@*): "The table legs are standing on the floor.",
},
{
    (*@\textcolor{green!50!black}{"child"}@*): "chair_001",
    (*@\textcolor{green!50!black}{"parent"}@*): "rug_001",
    (*@\textcolor{green!50!black}{"type"}@*): "rests_on",
    (*@\textcolor{green!50!black}{"confidence"}@*): 0.9,
    (*@\textcolor{green!50!black}{"evidence"}@*): "The chair legs are positioned on top of the rug.",
}
]
}
\end{tcblisting}

\section{Additional Experimental Details}
\label{app:experimental_details}

\subsection{Datasets and Reference Data}
\label{app:exp_datasets}

We evaluate on 9 BlendSwap~\cite{Azinovic_2022_CVPR} scenes with 93 foreground objects, 7 ScanNet++~\cite{Yeshwanth2023} scenes with 67 foreground objects, and 50 3D-FRONT scenes with 267 foreground objects. The ScanNet++ scenes are derived from ~\cite{Ni2024}, while the 3D-FRONT subset is derived from the 180-scene MIDI benchmark~\cite{Huang2025}. For the 3D-FRONT subset, initial filtering requires at least five one-to-one matches between SAM~3~\cite{carion2026sam} instance masks and GT object masks in each scene, with mask intersection over union greater than 0.5.
Foreground and background assignments are subsequently reviewed to construct the evaluation subset. We only select objects that have a high probability of human interaction and are not fixed in the structure as foreground. Other non-interactive objects are considered background. Each scene provides one RGB input image, and image rendering is evaluated at input camera estimated by MoGe-2~\cite{wang2026moge}. 

\subsection{Shared Inputs and Baseline Configurations}
\label{app:exp_baselines}

Our method and the baselines share SAM~3~\cite{carion2026sam} instance masks and MoGe-2~\cite{wang2026moge} ViT-L geometry predictions, used according to each method's input requirements.
The cached geometry predictions include depth, point maps, and predicted intrinsics, which are all in metric scale predicted by MoGe-2.
Input normals required by HoloScene~\cite{rw2_holoscene} are computed from the shared depth and intrinsics.
Foreground generation uses the original RGB context and selected SAM~3 masks.
Methods, including REST3D~\cite{rw2_rest3d} and HoloScene~\cite{rw2_holoscene}, require background information, so we additionally provide background masks and support information during their reconstruction. 
GT foreground meshes and masks are reserved for dataset preparation, evaluation, and the post-reconstruction background placement described below.

We aligned the GT or our background to the shared depth point map obtained from MoGe-2~\cite{wang2026moge} for all baselines and our method. SAGE~\cite{rw2_sage} receives observation-conditioned prompts containing RGB information, instance masks, object identities, and spatial and support information derived from the observations. The supplied background defines its planning and collision environment. Its native asset generation, property estimation, layout solving, and semantic and physical critics are retained. We use the latest model Gen2.5 for WorldGen~\cite{exp_worldgen}, which receives manually annotated segmentation masks based on SAM~3 segmentation results. For GPT6-Astra~\cite{gpt6astra}, we use high thinking mode with clear instructions for single-image reconstruction that is physically plausible. GPT is allowed to write codes and build scenes in Blender on its own. Then this workflow is summarized into a skill which is used in all the experiments. The detailed content of the skill is following:

\begin{lstlisting}[
  frame=single,
  basicstyle=\ttfamily\footnotesize,
  breaklines=true,
  columns=fullflexible,
  keepspaces=true,
  showstringspaces=false,
  xleftmargin=6pt,
  xrightmargin=6pt,
  framesep=6pt,
  escapeinside={(*@}{@*)}
]
(*@\textcolor{orange}{\# Input boundary}@*)

Generation may consume only the current original RGB, current foreground/background SAM3 masks and IDs, cached MoGe-2 depth with its intrinsics, and the explicitly authorized background mesh. Backproject depth with its documented pixel-center convention; do not apply metric_scale twice. Derive normals only from this depth. GT background inclusion is an explicit exception to the generic predicted-background protocol. Never duplicate support already inside it.

(*@\textcolor{orange}{\# Per-scene workflow}@*)

1. Read the actual dataset traversal index and allowlisted scene fields. Inspect RGB and every instance's mask/depth evidence. Validate dimensions, finite depth and normalized versus pixel intrinsics. Keep generation inputs separate from unrelated metadata.

2. Configure a single `(*@\textcolor{blue}{\textless project\textgreater/configs/\textless dataset\textgreater/\textless scene\textgreater.yaml}@*)` entry with effective inputs, registration, model choices, runtime and output settings. Resolve paths from project root. Use the project's dedicated dataset adapter.

3. Establish a reconstructed camera/floor coordinate frame from allowed depth and segmentation. Estimate the background transform from observable geometry: robust planes, corners, instance outlines and visible semantic anchors. Select rigid or similarity registration based on identifiable constraints, record the data, solver, residuals and complete transform. Preserve MoGe foreground metric scale. A picture-bottom scale estimate worked for breakfast_room; do not assume that anchor or its numeric scale exists elsewhere. Missing floor visibility does not authorize GT camera access; use other observable constraints or report the unresolved ambiguity.

4. Inspect the image and choose scene-appropriate procedural shapes. Fit dimensions, positions and orientations to depth and visible silhouettes. Complete hidden geometry with declared priors. Chairs, tables, sofas, cabinet bodies, thin utensils, lamps and hollow vessels require different structures; do not silently replace every object with a box, point cloud, billboard or copied whole scene. Use only RGB-derived or declared procedural materials. Inpaint occluded RGB texture regions only as a declared reconstruction operation.

5. Build closed foreground mesh components and physically connected assemblies in Blender. Set a support graph, contact heights and plausible support footprints. Resolve collisions by adjusting inferred geometry or pose within observed constraints; do not change the camera merely to improve appearance. Preserve editable ID-named objects, materials, camera and parameters in `(*@\textcolor{blue}{scene.blend}@*)`; pack required textures.

6. Export standard assets, reopen them and render from the complete exported scene using the reliable MoGe camera relationship. No GT camera and no post-hoc undeclared alignment. Keep original resolution and full pixel domain. Check Blender projection against the analytic intrinsics, and verify GLB axis conversion and pose application exactly once.

7. Check real triangles, finite vertices, instance membership, component closure, cross-object intersections, support contact, containment and static stability under declared assumptions. Distinguish contact from penetration with a recorded tolerance; a sampled or transverse-triangle test is not a continuous clearance certificate. Compare visible masks to SAM3 and depth to MoGe without calling these GT reconstruction metrics. Inspect the final PNG. Repair detected problems before marking complete; record remaining limitations honestly.
\end{lstlisting}

For other baselines, their official pretrained models and default input settings are used to re-implementation.
All our experiments are run on NVIDIA H200.

\input{tabs/X_suppl_blendswap_our_bg}

\subsection{Background Settings and Alignment}
\label{app:exp_alignment}

\begin{figure}[t]
    \centering
    \includegraphics[width=\columnwidth]{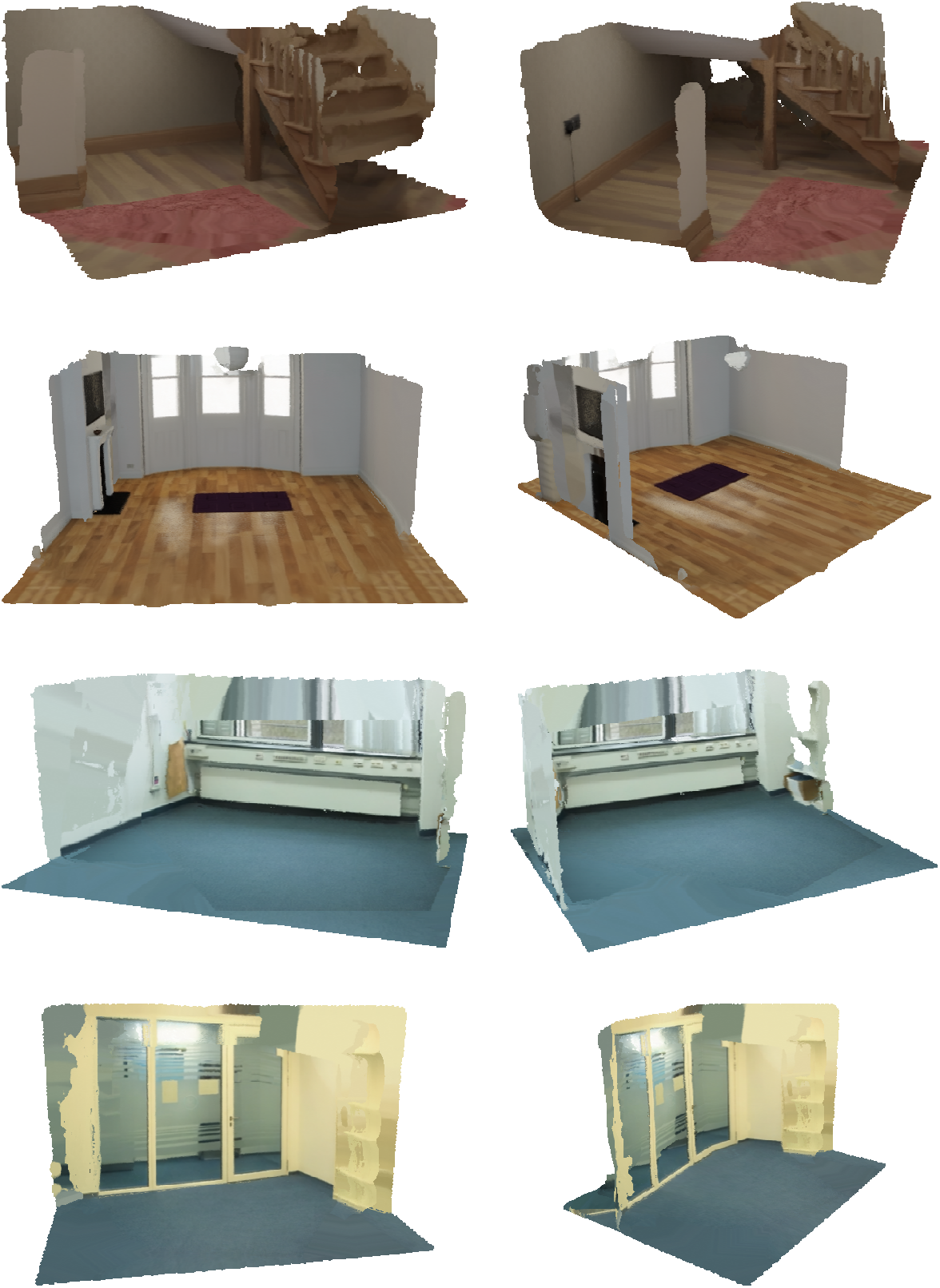}
    \vspace{-0.7cm}
    \caption{Examples of our reconstructed backgrounds.}
    \label{fig:recon_backgrounds} \vspace{-0.3cm}
\end{figure}

\phantom{xw}\textbf{Background Reconstruction}: For the predicted background, we utilize Qwen image editing model to remove all foreground objects. Then, a novel-view synthesis model NeoMap, based on Wan2.2-I2V-14b, is used to generate a novel-view video at three camera trajectories, including zoom out, arc left, and arc right. We use VGGT to reconstruct a point map of the generated novel-view background video, and convert the point map to a mesh with Screened Poisson Surface Reconstruction. Qualitative examples of our reconstructed background can be shown in Figure \ref{fig:recon_backgrounds}.

\textbf{Background Alignment}: We align the backgrounds directly to the point clouds predicted by MoGe-2 by ICP algorithm. After that, we align the foreground outputs for each baselines to MoGe-2 with the same method. Thus, the foreground and the background can be unified within the same world coordinates.

BlendSwap is evaluated with both GT and predicted backgrounds. 3D-FRONT is evaluated with GT room backgrounds cropped for the input camera. And ScanNet++ is evaluated with predicted backgrounds. Baselines share the same background within each setting. SAGE and REST3D use the background during layout or physical processing, while HoloScene retains its auxiliary background internally and adopts the shared background for output.

\subsection{Rendering Protocol}
\label{app:exp_rendering}

For all the results of each baseline, we retain their native textures or vertex colors and render them at the original input resolution using the same protocol within corresponding background setting. We use Blender 4.3.0 Cycles with 32 ray samples per pixel for results with GT background. And we use an unlit Open3D first-hit renderer with opaque, double-sided geometry and a white background for rays that miss the scene for results with predicted background.

\subsection{Metric Definitions and Aggregation}
\label{app:exp_metrics}

\phantom{xw}\textbf{Physical Plausibility}:
Predicted scenes are aligned to the GT gravity frame and scale before physical evaluation.
Each foreground object is simulated individually from rest using extended position-based dynamics (XPBD) for 1\,s over 240 steps.
The background and foreground objects preceding the evaluated object in the evaluation order remain fixed at their initial poses.
Objects following it in that order are omitted from its simulation context.

An object is stable if its final displacement is below 0.1\,m and its final rotation change is below 0.1\,rad.
Let $N_{\mathrm{expected}}$ denote the number of expected foreground objects and $N_{\mathrm{stable}}$ the number satisfying both conditions.
The stable-object rate is
\begin{equation}
\mathrm{Stable\ Rate}=100\,\frac{N_{\mathrm{stable}}}{N_{\mathrm{expected}}}.
\end{equation}
Missing or excluded expected foreground objects remain in the denominator and are assigned unstable status.

Strict surface penetration is tested on the original triangle meshes at their aligned initial poses.
A foreground object is counted as penetrating if its surface strictly crosses the background surface or that of any preceding foreground object.
Tangential contact and coplanar overlap without a surface crossing contribute zero to this count. 
Following the evaluation implementation, the reported rate is
\begin{equation}
\mathrm{Pen.\ Rate}=100\,\frac{N_{\mathrm{penetrating}}}{N_{\mathrm{present}}+1},
\end{equation}
where $N_{\mathrm{present}}$ is the number of foreground objects actually present, and $1$ is the count for background.

For the $N$ foreground objects participating in simulation, positional drift is the mean Euclidean displacement between initial and final positions,
\begin{equation}
\mathrm{Pos.\ Drift}=\frac{1}{N}\sum_{i=1}^{N}
\left\|\mathbf{x}_{i,T}-\mathbf{x}_{i,0}\right\|_2.
\end{equation}
Linear and angular speeds are measured after contact correction at each simulation step and averaged over time and then over objects,
\begin{align}
\mathrm{Lin.\ Vel.}&=\frac{1}{NT}\sum_{i=1}^{N}\sum_{t=1}^{T}\|\mathbf{v}_{i,t}\|_2,\\
\mathrm{Ang.\ Vel.}&=\frac{1}{NT}\sum_{i=1}^{N}\sum_{t=1}^{T}\|\boldsymbol{\omega}_{i,t}\|_2,
\end{align}
with $T=240$.
Positional drift, linear speed, and angular speed are reported in meters, meters per second, and radians per second, respectively.
Higher Stable Rate and lower values of the other physical metrics indicate better physical plausibility.

\textbf{Geometric Accuracy}:
Prediction and GT are first expressed in gravity-aligned coordinates.
Their foreground surfaces are used to fit a shared scene transformation comprising a uniform scale, a rotation about the gravity axis, and a three-dimensional translation.
Scene-level scores compare the combined foreground surfaces in GT metric space.

For predicted and GT surface samples $P$ and $G$, the symmetric Chamfer distance is
{\footnotesize
\begin{equation}
D(P,G)=\frac{1}{2}\left(
\frac{1}{|P|}\sum_{p\in P}\min_{g\in G}\|p-g\|_2+
\frac{1}{|G|}\sum_{g\in G}\min_{p\in P}\|g-p\|_2
\right).
\end{equation}
}

CD-S evaluates this expression in meters using Euclidean nearest-neighbor distances.
For a threshold $\tau$, precision $p_\tau$ is the fraction of predicted samples whose nearest GT sample lies at a distance strictly below $\tau$.
Recall $r_\tau$ is computed in the reverse direction.
The F-score is
\begin{equation}
F_\tau=\frac{2p_\tau r_\tau}{p_\tau+r_\tau},
\end{equation}
with $F_\tau=0$ when both precision and recall are zero.
F-Score-S uses $\tau=0.05$\,m.

Object-level evaluation reuses the scene transformation.
For each corresponding object pair, the axis-aligned bounding box of the GT scoring samples defines an axis-wise affine normalization mapping each GT coordinate range to $[-0.95,0.95]$.
The same normalization is applied to the predicted samples, retaining residual position and size errors after scene registration.
CD-O evaluates $D(P,G)$ in this normalized space, and F-Score-O uses a distance threshold of 0.05 in the same space.
For IoU-B, axis-aligned bounding boxes $B_P$ and $B_G$ are constructed from all valid mesh vertices after scene registration and the shared GT-based normalization.
Their overlap is measured as
\begin{equation}
\mathrm{IoU\text{-}B}=\frac{\operatorname{Vol}(B_P\cap B_G)}{\operatorname{Vol}(B_P\cup B_G)}.
\end{equation}
Lower Chamfer distances and higher F-scores and IoU-B indicate better geometric agreement.
Object-level geometric scores are first averaged within each scene.
Physical and geometric scene scores are then averaged with equal weight across scenes.

\textbf{Input-view Image Quality}:
Each rendered reconstruction is compared with its original input image using the full RGB image at matching resolution.
Rendering follows Appendix~\ref{app:exp_rendering}.
For RGB values in $[0,1]$, PSNR is computed from the full-image mean squared error,
\begin{equation}
\mathrm{PSNR}=10\log_{10}\left(\frac{1}{\mathrm{MSE}}\right).
\end{equation}
SSIM measures local luminance, contrast, and structural agreement using Gaussian-weighted windows with $\sigma=1.5$ and population covariance.
LPIPS uses the AlexNet variant, version 0.1, to measure perceptual differences between the two images.
Higher PSNR and SSIM and lower LPIPS indicate better image agreement.
Visual scores are averaged with equal weight over evaluated scenes.

\section{Additional Results}
\label{app:additional_results}

\subsection{More Quantitative Results}\label{app:more_quantitative_res}

In addition to the quantitative results on BlendSwap with GT backgrounds in Table~\ref{tab:reconstruction-comparison}, we also compared quantitative results across various metrics using predicted backgrounds as illustrated in Table~\ref{tab:comparison-full}. This demonstrates our method's generalization ability across different backgrounds while proving that our entire pipeline supports end-to-end generation from background to foreground.

\subsection{More Qualitative Results for Ablation Study}\label{app:ablation_res}

\begin{figure*}[t]
\centering
  \includegraphics[width=1.0\linewidth]{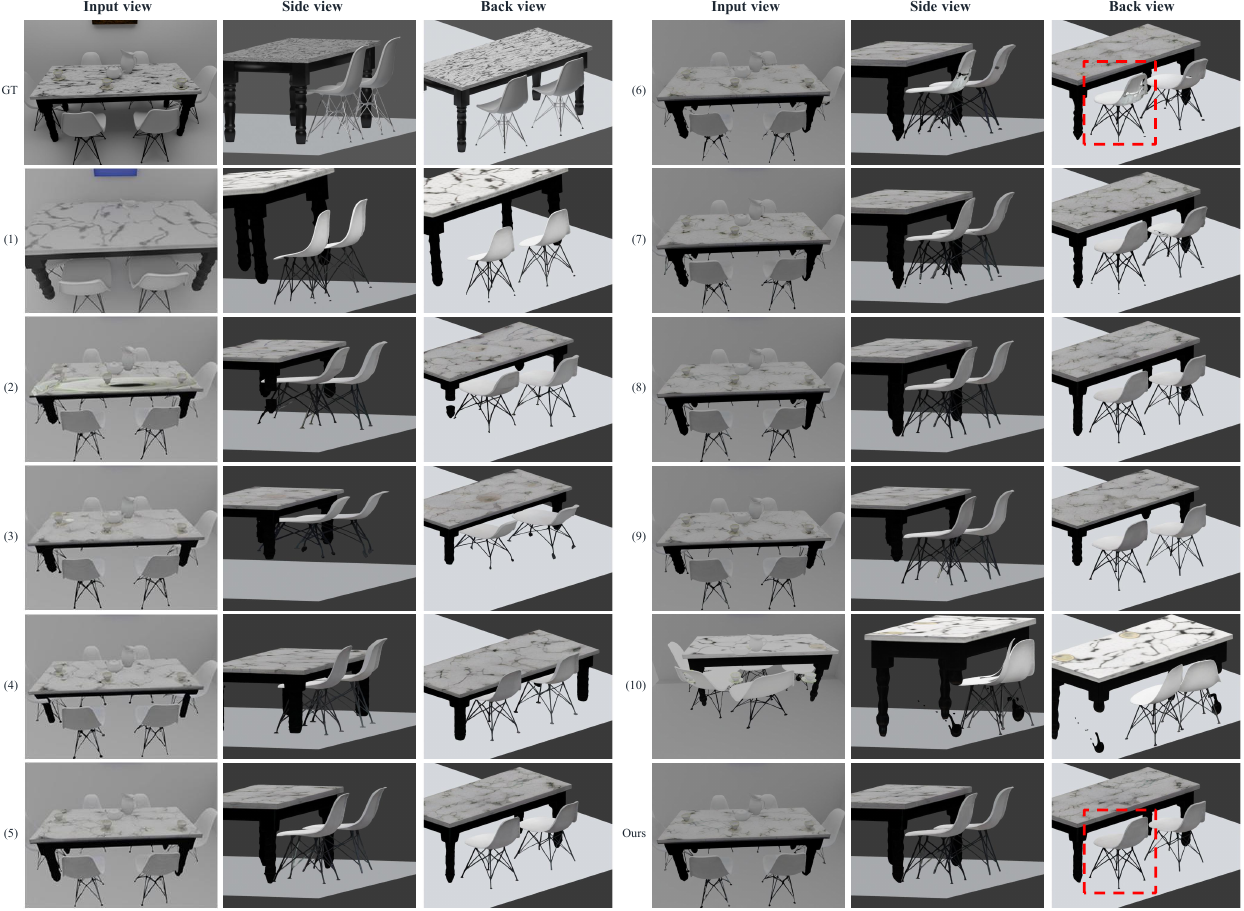}
\caption{Qualitative results for ablation study, which illustrate the input, side, and back views of breakfast room in BlendSwap.}
\label{fig:ablation_breakfast_room}
\vspace{-0.4cm}
\end{figure*}

More qualitative results for our ablation study are presented in Figure~\ref{fig:ablation_breakfast_room}. Our full pipeline (the \textbf{Ours} row in Figure~\ref{fig:ablation_breakfast_room}) achieves high physical plausibility in both object layouts and shapes. Notably, in ablation \textbf{(6) Remove Visual-Physical Aligned Regeneration}, omitting this module can introduce small holes in occluded regions of the reconstructed mesh, as seen in the highlighted chair in Figure~\ref{fig:ablation_breakfast_room}.

\subsection{More Qualitative Comparisons}
\label{app:complete_results}

\begin{figure*}[t]
\centering
  \includegraphics[width=0.8\linewidth]{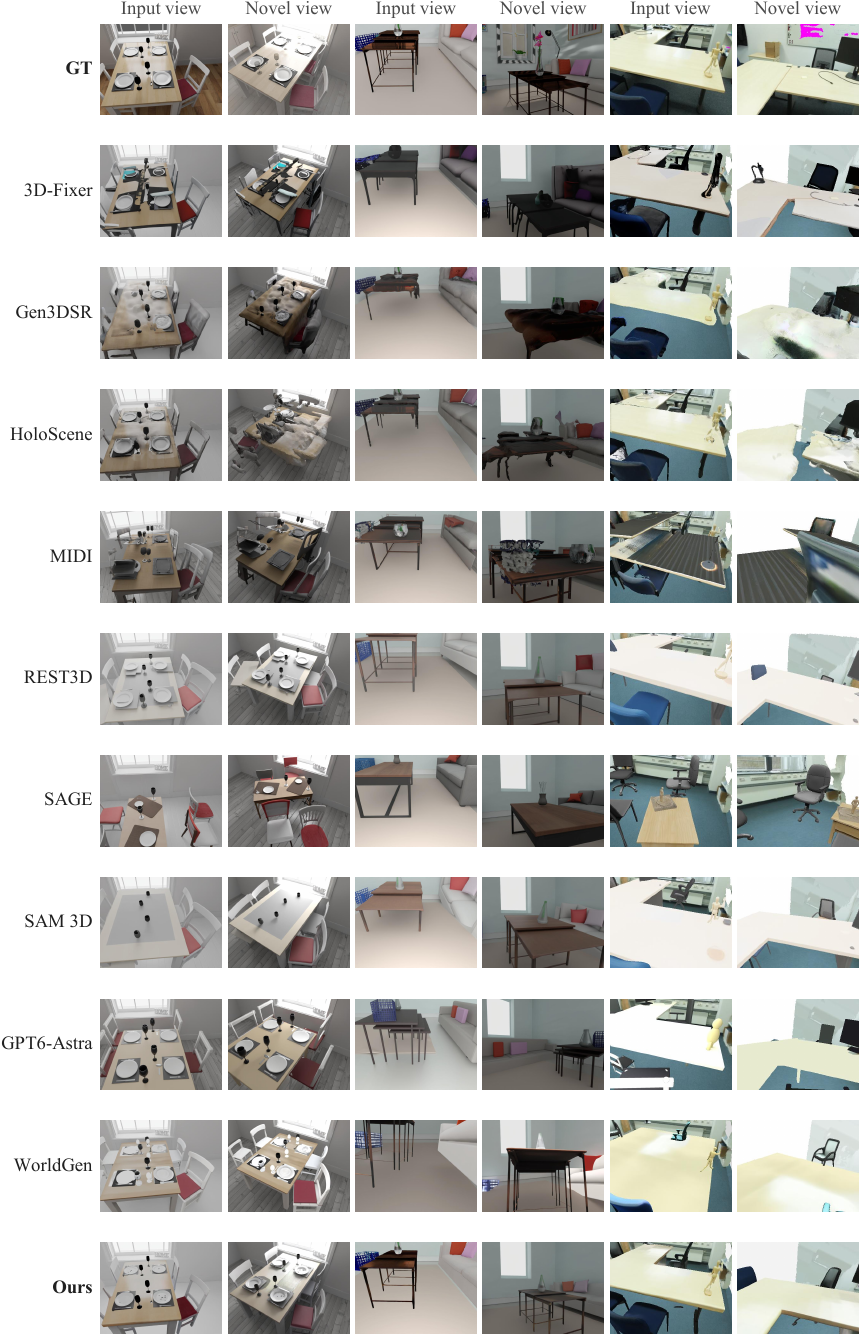}
\caption{Qualitative results of our method and baselines on BlendSwap and ScanNet++.}
\label{fig:more_qualitative_comparisons}
\vspace{-0.4cm}
\end{figure*}

\begin{figure*}[t]
\centering
  \includegraphics[width=0.99\linewidth]{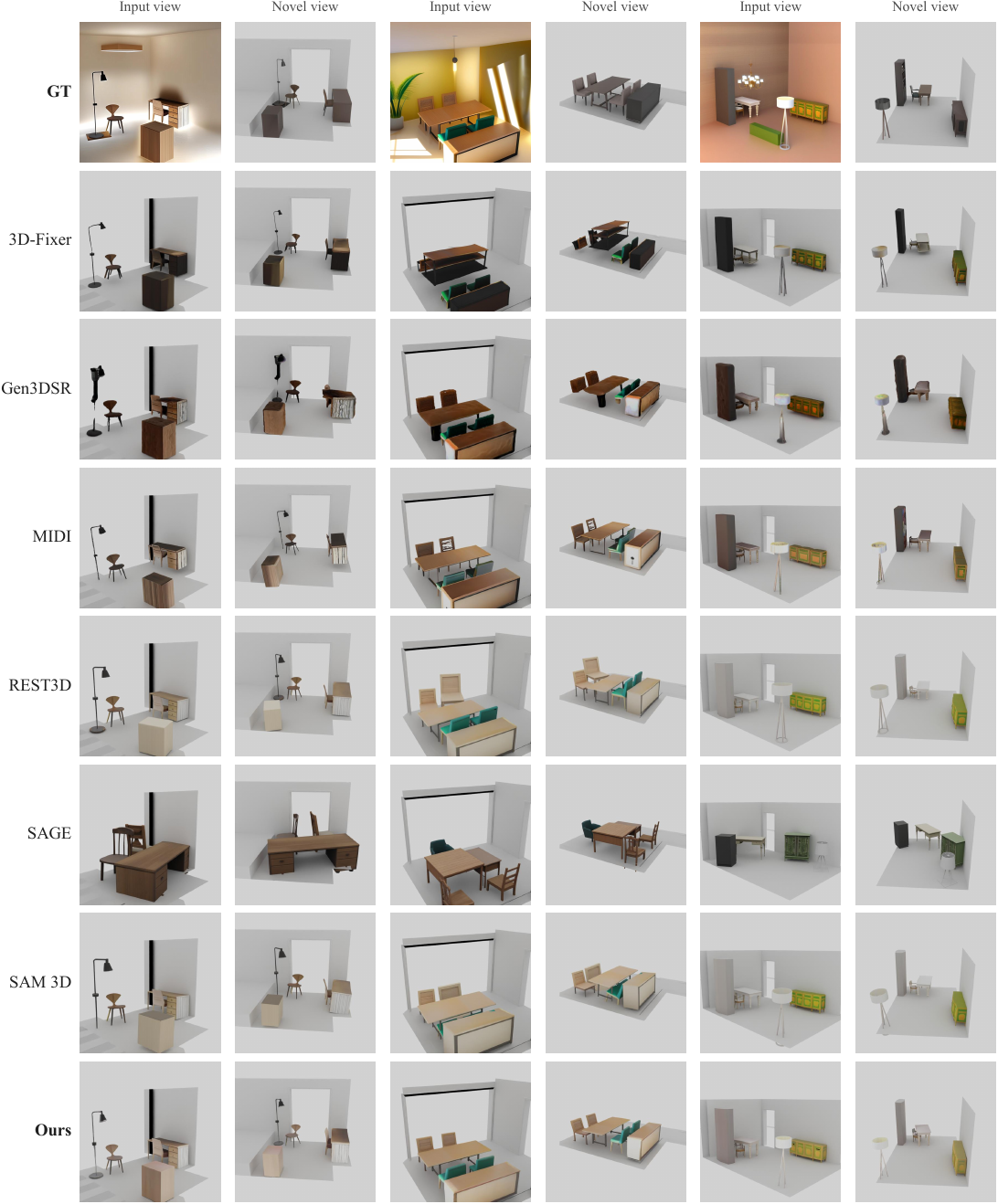}
\caption{Qualitative results of our method and baselines on 3D-FRONT.}
\label{fig:more_qualitative_comparisons_3DFRONT}
\end{figure*}

More qualitative comparisons on BlendSwap and ScanNet++ are illustrated in Figure~\ref{fig:more_qualitative_comparisons}. Additional qualitative comparisons on 3D-FRONT are presented in Figure \ref{fig:more_qualitative_comparisons_3DFRONT}.

%% file: tabs/X_suppl_blendswap_our_bg.tex
\begin{table*}[htbp!]
\centering
\caption{Comparison of scene reconstruction methods on BlendSwap with reconstructed background.}\vspace{-0.2cm}
\label{tab:comparison-full}
\resizebox{\textwidth}{!}{%
\begin{tabular}{lrccccccccccccc}
\toprule
& & \multicolumn{5}{c}{Physics Metrics}
  & \multicolumn{3}{c}{Visual Metrics}
  & \multicolumn{5}{c}{Geometric Metrics} \\
\cmidrule(lr){3-7}
\cmidrule(lr){8-10}
\cmidrule(lr){11-15}
&
& \shortstack{Stable$\uparrow$}
& \shortstack{Pen.$\downarrow$}
& \shortstack{Pos. Drift$\downarrow$}
& \shortstack{Lin. Vel.$\downarrow$}
& \shortstack{Ang. Vel.$\downarrow$}
& \shortstack{PSNR$\uparrow$}
& \shortstack{SSIM$\uparrow$}
& \shortstack{LPIPS$\downarrow$}
& \shortstack{CD-S$\downarrow$}
& \shortstack{F-Score-S$\uparrow$}
& \shortstack{CD-O$\downarrow$}
& \shortstack{F-Score-O$\uparrow$}
& \shortstack{IoU-B$\uparrow$} \\
\midrule
& MIDI~\cite{Huang2025} & 16.1 & 37.3 & 0.775 & 1.011 & 3.009 & 16.518 & 0.651 & 0.431 & 0.123 & 0.317 & 16.2521 & 0.028 & 0.079 \\
& SAM 3D~\cite{rw2_sam3d} & 26.8 & 58.9 & 0.158 & 0.540 & 5.540 & 12.325 & 0.636 & 0.470 & \underline{0.052} & 0.624 & 2.8738 & 0.125 & 0.300 \\
& 3D-Fixer~\cite{rw2_fixer} & 54.7 & 48.1 & 0.156 & 0.273 & 2.604 & 15.707 & 0.660 & 0.386 & 0.052 & \underline{0.649} & \underline{2.3362} & \underline{0.164} & \underline{0.308} \\
& Gen3DSR~\cite{Dogaru2025} & 44.0 & 62.5 & 0.204 & 0.408 & 4.042 & \underline{18.407} & 0.723 & 0.355 & 0.080 & 0.471 & 3.1350 & 0.089 & 0.249 \\
\smash{\raisebox{-0.5\height}{\rotatebox{90}{BlendSwap}}}
& REST3D~\cite{rw2_rest3d} & 42.1 & 37.0 & 0.193 & 0.402 & \underline{1.676} & 12.716 & 0.637 & 0.500 & 0.068 & 0.543 & 3.9703 & 0.097 & 0.240 \\
& HoloScene~\cite{rw2_holoscene} & 15.6 & \underline{14.0} & 0.739 & 0.844 & 2.489 & 17.992 & \underline{0.749} & \underline{0.329} & 0.112 & 0.326 & 10.9305 & 0.037 & 0.104 \\
& SAGE~\cite{rw2_sage} & 46.6 & 24.9 & 0.160 & 0.324 & 6.804 & 14.767 & 0.648 & 0.539 & 0.171 & 0.201 & 20.9310 & 0.021 & 0.049 \\
& WorldGen~\cite{exp_worldgen} & \underline{63.3} & 38.1 & \underline{0.117} & \underline{0.217} & 2.215 & 15.126 & 0.675 & 0.386 & 0.054 & 0.643 & 4.1858 & 0.125 & 0.258 \\
& GPT-6 Astra~\cite{gpt6astra} & 28.4 & 31.3 & 0.488 & 0.601 & 2.142 & 14.375 & 0.646 & 0.460 & 0.225 & 0.207 & 12.2657 & 0.017 & 0.050 \\
& \textbf{\nickname{} (Ours)} & \textbf{88.2} & \textbf{0.0} & \textbf{0.021} & \textbf{0.031} & \textbf{0.292} & \textbf{19.282} & \textbf{0.758} & \textbf{0.283} & \textbf{0.038} & \textbf{0.761} & \textbf{1.2381} & \textbf{0.259} & \textbf{0.448} \\
\bottomrule
\end{tabular}%
}\vspace{-0.2cm}
\end{table*}

%% file: main.bbl
\begin{thebibliography}{61}
\providecommand{\natexlab}[1]{#1}
\providecommand{\url}[1]{\texttt{#1}}
\expandafter\ifx\csname urlstyle\endcsname\relax
  \providecommand{\doi}[1]{doi: #1}\else
  \providecommand{\doi}{doi: \begingroup \urlstyle{rm}\Url}\fi

\bibitem[Ardelean et~al.(2025)Ardelean, {\"O}zer, and Egger]{Dogaru2025}
Andreea Ardelean, Mert {\"O}zer, and Bernhard Egger.
\newblock Gen3dsr: Generalizable 3d scene reconstruction via divide and conquer from a single view.
\newblock \emph{3DV}, 2025.

\bibitem[Azinovi\'c et~al.(2022)Azinovi\'c, Martin-Brualla, Goldman, Nie{\ss}ner, and Thies]{Azinovic_2022_CVPR}
Dejan Azinovi\'c, Ricardo Martin-Brualla, Dan~B Goldman, Matthias Nie{\ss}ner, and Justus Thies.
\newblock Neural rgb-d surface reconstruction.
\newblock In \emph{CVPR}, 2022.

\bibitem[Bochkovskii et~al.(2025)Bochkovskii, Delaunoy, Germain, Santos, Zhou, Richter, and Koltun]{Bochkovskii2025}
Aleksei Bochkovskii, Ama{\"{e}}l Delaunoy, Hugo Germain, Marcel Santos, Yichao Zhou, Stephan~R. Richter, and Vladlen Koltun.
\newblock {Depth Pro: Sharp Monocular Metric Depth in Less Than a Second}.
\newblock \emph{ICLR}, 2025.

\bibitem[Carion et~al.(2026)Carion, Gustafson, Hu, Debnath, Hu, Suris Coll-Vinent, Ryali, Alwala, Khedr, Huang, et~al.]{carion2026sam}
Nicolas Carion, Laura Gustafson, Yuan-Ting Hu, Shoubhik Debnath, Ronghang Hu, Didac Suris Coll-Vinent, Chaitanya Ryali, Kalyan~Vasudev Alwala, Haitham Khedr, Andrew Huang, et~al.
\newblock Sam 3: Segment anything with concepts.
\newblock \emph{ICLR}, 2026.

\bibitem[Chen et~al.(2025{\natexlab{a}})Chen, Li, Cai, Jiang, Qian, Kang, Gao, Zhao, Mao, and Zhang]{chen2025haif}
Jianing Chen, Zehao Li, Yujun Cai, Hao Jiang, Chengxuan Qian, Juyuan Kang, Shuqin Gao, Honglong Zhao, Tianlu Mao, and Yucheng Zhang.
\newblock Haif-gs: Hierarchical and induced flow-guided gaussian splatting for dynamic scene.
\newblock In \emph{NeurIPS}, 2025{\natexlab{a}}.

\bibitem[Chen et~al.(2026{\natexlab{a}})Chen, Li, Cai, Jiang, Gao, Zhao, Mao, and Zhang]{chen2025tokens}
Jianing Chen, Zehao Li, Yujun Cai, Hao Jiang, Shuqin Gao, Honglong Zhao, Tianlu Mao, and Yucheng Zhang.
\newblock From tokens to nodes: Semantic-guided motion control for dynamic 3d gaussian splatting.
\newblock In \emph{ICLR}, 2026{\natexlab{a}}.

\bibitem[Chen et~al.(2025{\natexlab{b}})Chen, Zhou, Zhao, Wang, Zhang, Huang, Sun, Wen, and Li]{Chen2025}
Luxi Chen, Zihan Zhou, Min Zhao, Yikai Wang, Ge Zhang, Wenhao Huang, Hao Sun, Ji-Rong Wen, and Chongxuan Li.
\newblock Flexworld: Progressively expanding 3d scenes for flexiable-view synthesis.
\newblock \emph{arXiv preprint arXiv:2503.13265}, 2025{\natexlab{b}}.

\bibitem[Chen et~al.(2026{\natexlab{b}})Chen, Chu, Gleize, Liang, Sax, Tang, Wang, Guo, Hardin, Li, et~al.]{rw2_sam3d}
Xingyu Chen, Fu-Jen Chu, Pierre Gleize, Kevin~J Liang, Alexander Sax, Hao Tang, Weiyao Wang, Michelle Guo, Thibaut Hardin, Xiang Li, et~al.
\newblock Sam 3d: 3dfy anything in images.
\newblock \emph{CVPR}, 2026{\natexlab{b}}.

\bibitem[Chen et~al.(2024)Chen, Xie, Zong, Li, Gao, Yang, Wu, and Jiang]{Chen2024atlas3d}
Yunuo Chen, Tianyi Xie, Zeshun Zong, Xuan Li, Feng Gao, Yin Yang, Ying~Nian Wu, and Chenfanfu Jiang.
\newblock {Atlas3D: Physically Constrained Self-Supporting Text-to-3D for Simulation and Fabrication}.
\newblock \emph{NeurIPS}, 2024.

\bibitem[Choy et~al.(2016)Choy, Xu, Gwak, Chen, and Savarese]{Chan2016}
Christopher~B. Choy, Danfei Xu, JunYoung Gwak, Kevin Chen, and Silvio Savarese.
\newblock {3D-R2N2: A Unified Approach for Single and Multi-view 3D Object Reconstruction}.
\newblock \emph{ECCV}, 2016.

\bibitem[Chu et~al.(2023)Chu, Zhang, Liu, and Wang]{Chu2023}
Tao Chu, Pan Zhang, Qiong Liu, and Jiaqi Wang.
\newblock {BUOL: A Bottom-Up Framework with Occupancy-Aware Lifting for Panoptic 3D Scene Reconstruction From a Single Image}.
\newblock \emph{CVPR}, 2023.

\bibitem[Dahnert et~al.(2021)Dahnert, Hou, Niessner, and Dai]{Dahnert2021}
Manuel Dahnert, Ji Hou, Matthias Niessner, and Angela Dai.
\newblock {Panoptic 3D Scene Reconstruction From a Single RGB Image}.
\newblock \emph{NeurIPS}, 2021.

\bibitem[Dong et~al.(2024)Dong, Zuo, Gu, Yuan, Zhao, Dong, Bo, and Huang]{Dong2024}
Yuan Dong, Qi Zuo, Xiaodong Gu, Weihao Yuan, Zhengyi Zhao, Zilong Dong, Liefeng Bo, and Qixing Huang.
\newblock {GPLD3D: Latent Diffusion of 3D Shape Generative Models by Enforcing Geometric and Physical Priors}.
\newblock \emph{CVPR}, 2024.

\bibitem[Du et~al.(2018)Du, Liu, Basevi, Leonardis, Freeman, Tenenbaum, and Wu]{Du2018}
Yilun Du, Zhijian Liu, Hector Basevi, Ales Leonardis, Bill Freeman, Josh Tenenbaum, and Jiajun Wu.
\newblock Learning to exploit stability for 3d scene parsing.
\newblock \emph{NeurIPS}, 2018.

\bibitem[Fan et~al.(2017)Fan, Su, and Guibas]{Fan2017}
Haoqiang Fan, Hao Su, and Leonidas Guibas.
\newblock {A Point Set Generation Network for 3D Object Reconstruction from a Single Image}.
\newblock \emph{CVPR}, 2017.

\bibitem[Fu et~al.(2021)Fu, Cai, Gao, Zhang, Wang, Li, Zeng, Sun, Jia, Zhao, et~al.]{fu20213d}
Huan Fu, Bowen Cai, Lin Gao, Ling-Xiao Zhang, Jiaming Wang, Cao Li, Qixun Zeng, Chengyue Sun, Rongfei Jia, Binqiang Zhao, et~al.
\newblock 3d-front: 3d furnished rooms with layouts and semantics.
\newblock In \emph{ICCV}, 2021.

\bibitem[Gkioxari et~al.(2019)Gkioxari, Malik, and Johnson]{Gkioxari2019}
Georgia Gkioxari, Jitendra Malik, and Justin Johnson.
\newblock {Mesh R-CNN}.
\newblock \emph{ICCV}, 2019.

\bibitem[Groueix et~al.(2018)Groueix, Fisher, Kim, Russell, and Aubry]{Groueix2018}
Thibault Groueix, Matthew Fisher, V~G Kim, B~C Russell, and M Aubry.
\newblock {A Papier-Mache Approach to Learning 3D Surface Generation}.
\newblock \emph{CVPR}, 2018.

\bibitem[Guo et~al.(2024)Guo, Wang, Ma, Zhang, Owens, Gan, Tenenbaum, He, and Matusik]{Guo2024}
Minghao Guo, Bohan Wang, Pingchuan Ma, Tianyuan Zhang, Crystal~Elaine Owens, Chuang Gan, Joshua~B. Tenenbaum, Kaiming He, and Wojciech Matusik.
\newblock {Physically Compatible 3D Object Modeling from a Single Image}.
\newblock \emph{NeurIPS}, 2024.

\bibitem[Hong et~al.(2024)Hong, Zhang, Gu, Bi, Zhou, Liu, Liu, Sunkavalli, Bui, and Tan]{Hong2024}
Yicong Hong, Kai Zhang, Jiuxiang Gu, Sai Bi, Yang Zhou, Difan Liu, Feng Liu, Kalyan Sunkavalli, Trung Bui, and Hao Tan.
\newblock {LRM: Large Reconstruction Model for Single Image to 3D}.
\newblock \emph{ICLR}, 2024.

\bibitem[Huang et~al.(2025)Huang, Guo, An, Yang, Li, Zou, Liang, Liu, Cao, and Sheng]{Huang2025}
Zehuan Huang, Yuan-Chen Guo, Xingqiao An, Yunhan Yang, Yangguang Li, Zi-Xin Zou, Ding Liang, Xihui Liu, Yan-Pei Cao, and Lu Sheng.
\newblock {MIDI: Multi-Instance Diffusion for Single Image to 3D Scene Generation}.
\newblock \emph{CVPR}, 2025.

\bibitem[{Hyper3D}(2026)]{exp_worldgen}
{Hyper3D}.
\newblock {WorldGen: AI 3D World Generator from Images}.
\newblock Hyper3D, 2026.

\bibitem[Izadinia et~al.(2017)Izadinia, Shan, and Seitz]{Izadinia2017}
Hamid Izadinia, Qi Shan, and Steven~M Seitz.
\newblock {IM2CAD}.
\newblock \emph{CVPR}, 2017.

\bibitem[Kato et~al.(2018)Kato, Ushiku, and Harada]{Kato2017}
Hiroharu Kato, Yoshitaka Ushiku, and Tatsuya Harada.
\newblock {Neural 3D Mesh Renderer}.
\newblock \emph{CVPR}, 2018.

\bibitem[Kulkarni et~al.(2019)Kulkarni, Misra, Tulsiani, and Gupta]{Kulkarni2019}
Nilesh Kulkarni, Ishan Misra, Shubham Tulsiani, and Abhinav Gupta.
\newblock {3D-RelNet: Joint object and relational network for 3D prediction}.
\newblock \emph{ICCV}, 2019.

\bibitem[Kuo et~al.(2020)Kuo, Angelova, Lin, and Dai]{Kuo2020}
Weicheng Kuo, Anelia Angelova, Tsung-yi Lin, and Angela Dai.
\newblock {Mask2CAD: 3D Shape Prediction by Learning to Segment and Retrieve}.
\newblock \emph{ECCV}, 2020.

\bibitem[Lee et~al.(2026)Lee, Baik, Kim, Kim, Cha, and Joo]{rw2_simuscene}
Inhee Lee, Sangwon Baik, Sungjoo Kim, Hyeonwoo Kim, Hyunsoo Cha, and Hanbyul Joo.
\newblock Simuscene: Simulation-ready compositional 3d scene reconstruction from a single image.
\newblock \emph{NeurIPS}, 2026.

\bibitem[Li et~al.(2026{\natexlab{a}})Li, Shao, Lu, Fu, Chen, Jain, and Chandraker]{rw2_phiscene}
Haodong Li, Lulu Shao, Haolin Lu, Yu Fu, Yen-Ru Chen, Seemandhar Jain, and Manmohan Chandraker.
\newblock $\phi$-scene: Physically grounded image-to-3d scene reconstruction.
\newblock \emph{arXiv preprint arXiv:2606.21596}, 2026{\natexlab{a}}.

\bibitem[Li et~al.(2026{\natexlab{b}})Li, Zhang, Yang, Zhang, Huang, Lin, and Yang]{li2026neomap}
Jinxi Li, Tianyi Zhang, Yafei Yang, Zihui Zhang, Peng Huang, Koon Wing~Macgyver Lin, and Bo Yang.
\newblock Neomap: Training-free novel-view synthesis from single images and videos.
\newblock \emph{ECCV}, 2026{\natexlab{b}}.

\bibitem[Liu et~al.(2023)Liu, Wu, {Van Hoorick}, Tokmakov, Zakharov, and Vondrick]{Liu2023c}
Ruoshi Liu, Rundi Wu, Basile {Van Hoorick}, Pavel Tokmakov, Sergey Zakharov, and Carl Vondrick.
\newblock {Zero-1-to-3: Zero-shot One Image to 3D Object}.
\newblock \emph{ICCV}, 2023.

\bibitem[Ma et~al.(2026)Ma, Wang, Ugrinovic, Litman, and Kitani]{rw2_rest3d}
Xiaoxuan Ma, Jiashun Wang, Nicolas Ugrinovic, Yehonathan Litman, and Kris Kitani.
\newblock Rest3d: Reconstructing physically stable 3d scenes from a single image.
\newblock \emph{SIGGRAPH Asia}, 2026.

\bibitem[Mescheder et~al.(2019)Mescheder, Oechsle, Niemeyer, Nowozin, and Geiger]{Mescheder2019}
Lars Mescheder, Michael Oechsle, Michael Niemeyer, Sebastian Nowozin, and Andreas Geiger.
\newblock {Occupancy Networks: Learning 3D Reconstruction in Function Space}.
\newblock \emph{CVPR}, 2019.

\bibitem[Mezghanni et~al.(2021)Mezghanni, Boulkenafed, Lieutier, and Ovsjanikov]{Mezghanni2021}
Mariem Mezghanni, Malika Boulkenafed, Andre Lieutier, and Maks Ovsjanikov.
\newblock {Physically-aware Generative Network for 3D Shape Modeling}.
\newblock \emph{CVPR}, 2021.

\bibitem[Mezghanni et~al.(2022)Mezghanni, Bodrito, Boulkenafed, and Ovsjanikov]{Mezghanni2022}
Mariem Mezghanni, Theo Bodrito, Malika Boulkenafed, and Maks Ovsjanikov.
\newblock {Physical Simulation Layer for Accurate 3D Modeling}.
\newblock \emph{CVPR}, 2022.

\bibitem[Mittal et~al.(2022)Mittal, Cheng, Singh, and Tulsiani]{Mittal2022}
Paritosh Mittal, Yen-chi Cheng, Maneesh Singh, and Shubham Tulsiani.
\newblock {AutoSDF: Shape Priors for 3D Completion, Reconstruction and Generation}.
\newblock \emph{CVPR}, 2022.

\bibitem[M{\"{u}}ller et~al.(2024)M{\"{u}}ller, Schwarz, Roessle, Porzi, Bul{\`{o}}, Nie{\ss}ner, and Kontschieder]{Muller2024}
Norman M{\"{u}}ller, Katja Schwarz, Barbara Roessle, Lorenzo Porzi, Samuel~Rota Bul{\`{o}}, Matthias Nie{\ss}ner, and Peter Kontschieder.
\newblock {MultiDiff: Consistent Novel View Synthesis from a Single Image}.
\newblock \emph{CVPR}, 2024.

\bibitem[Ni et~al.(2024)Ni, Chen, Jing, Jiang, Wang, Dai, Li, Zhu, Zhu, and Huang]{Ni2024}
Junfeng Ni, Yixin Chen, Bohan Jing, Nan Jiang, Bin Wang, Bo Dai, Puhao Li, Yixin Zhu, Song-Chun Zhu, and Siyuan Huang.
\newblock Phyrecon: Physically plausible neural scene reconstruction.
\newblock \emph{NeurIPS}, 2024.

\bibitem[{OpenAI}(2026)]{gpt6astra}
{OpenAI}.
\newblock {GPT-6 Astra: A New Generation of Intelligence}.
\newblock OpenAI, 2026.

\bibitem[Park et~al.(2019)Park, Florence, Straub, Newcombe, and Lovegrove]{Park2019}
Jeong~Joon Park, Peter Florence, Julian Straub, Richard Newcombe, and Steven Lovegrove.
\newblock {DeepSDF: Learning Continuous Signed Distance Functions for Shape Representation}.
\newblock \emph{CVPR}, 2019.

\bibitem[Poole et~al.(2023)Poole, Jain, Barron, and Mildenhall]{Poole2023}
Ben Poole, Ajay Jain, Jonathan~T. Barron, and Ben Mildenhall.
\newblock Dreamfusion: Text-to-3d using 2d diffusion.
\newblock \emph{ICLR}, 2023.

\bibitem[Roessle et~al.(2024)Roessle, M{\"u}ller, Porzi, Bul{\`o}, Kontschieder, Dai, and Nie{\ss}ner]{Roessle2024}
Barbara Roessle, Norman M{\"u}ller, Lorenzo Porzi, Samuel~Rota Bul{\`o}, Peter Kontschieder, Angela Dai, and Matthias Nie{\ss}ner.
\newblock L3dg: Latent 3d gaussian diffusion.
\newblock \emph{SIGGRAPH Asia}, 2024.

\bibitem[Seo et~al.(2024)Seo, Fukuda, Shibuya, Narihira, Murata, Hu, Lai, Kim, and Mitsufuji]{Seo2024}
Junyoung Seo, Kazumi Fukuda, Takashi Shibuya, Takuya Narihira, Naoki Murata, Shoukang Hu, Chieh-Hsin Lai, Seungryong Kim, and Yuki Mitsufuji.
\newblock Genwarp: Single image to novel views with semantic-preserving generative warping.
\newblock \emph{NeurIPS}, 2024.

\bibitem[Szymanowicz et~al.(2025)Szymanowicz, Insafutdinov, Zheng, Campbell, Henriques, Rupprecht, and Vedaldi]{Szymanowicz2025}
Stanislaw Szymanowicz, Eldar Insafutdinov, Chuanxia Zheng, Dylan Campbell, Jo{\~{a}}o~F. Henriques, Christian Rupprecht, and Andrea Vedaldi.
\newblock Flash3d: Feed-forward generalisable 3d scene reconstruction from a single image.
\newblock \emph{3DV}, 2025.

\bibitem[Tulsiani et~al.(2018)Tulsiani, Gupta, Fouhey, Efros, and Malik]{Tulsiani2017c}
S Tulsiani, S Gupta, D Fouhey, A~A. Efros, and J Malik.
\newblock Factoring shape, pose, and layout from the 2d image of a 3d scene.
\newblock \emph{CVPR}, 2018.

\bibitem[Wang et~al.(2025)Wang, Liu, Liu, Wang, Dong, and Yang]{Wang2024}
Haiping Wang, Yuan Liu, Ziwei Liu, Wenping Wang, Zhen Dong, and Bisheng Yang.
\newblock Vistadream: Sampling multiview consistent images for single-view scene reconstruction.
\newblock \emph{ICCV}, 2025.

\bibitem[Wang et~al.(2026)Wang, Xu, Dong, Deng, Xiang, Lv, Sun, Tong, and Yang]{wang2026moge}
Ruicheng Wang, Sicheng Xu, Yue Dong, Yu Deng, Jianfeng Xiang, Zelong Lv, Guangzhong Sun, Xin Tong, and Jiaolong Yang.
\newblock Moge-2: Accurate monocular geometry with metric scale and sharp details.
\newblock \emph{NeurIPS}, 2026.

\bibitem[Wang et~al.(2024)Wang, Wang, Chen, Xiang, Chen, Yu, Li, Su, and Zhu]{Wang2024crm}
Zhengyi Wang, Yikai Wang, Yifei Chen, Chendong Xiang, Shuo Chen, Dajiang Yu, Chongxuan Li, Hang Su, and Jun Zhu.
\newblock Crm: Single image to 3d textured mesh with convolutional reconstruction model.
\newblock \emph{ECCV}, 2024.

\bibitem[Wu et~al.(2025)Wu, Iliash, Ritchie, Savva, and Chang]{rw2_diorama}
Qirui Wu, Denys Iliash, Daniel Ritchie, Manolis Savva, and Angel~X Chang.
\newblock Diorama: Unleashing zero-shot single-view 3d indoor scene modeling.
\newblock \emph{ICCV}, 2025.

\bibitem[Xia et~al.(2026{\natexlab{a}})Xia, Li, Li, Ma, Xu, Liu, Cui, Lin, Ma, Wang, et~al.]{rw2_sage}
Hongchi Xia, Xuan Li, Zhaoshuo Li, Qianli Ma, Jiashu Xu, Ming-Yu Liu, Yin Cui, Tsung-Yi Lin, Wei-Chiu Ma, Shenlong Wang, et~al.
\newblock Sage: Scalable agentic 3d scene generation for embodied ai.
\newblock \emph{CVPR}, 2026{\natexlab{a}}.

\bibitem[Xia et~al.(2026{\natexlab{b}})Xia, Lin, Hsu, Leboutet, Gao, Paulitsch, Ummenhofer, and Wang]{rw2_holoscene}
Hongchi Xia, Chih-Hao Lin, Hao-Yu Hsu, Quentin Leboutet, Katelyn Gao, Michael Paulitsch, Benjamin Ummenhofer, and Shenlong Wang.
\newblock Holoscene: Simulation-ready interactive 3d worlds from a single video.
\newblock \emph{NeurIPS}, 2026{\natexlab{b}}.

\bibitem[Xiang et~al.(2025)Xiang, Lv, Xu, Deng, Wang, Zhang, Chen, Tong, and Yang]{trellis}
Jianfeng Xiang, Zelong Lv, Sicheng Xu, Yu Deng, Ruicheng Wang, Bowen Zhang, Dong Chen, Xin Tong, and Jiaolong Yang.
\newblock Structured 3d latents for scalable and versatile 3d generation.
\newblock \emph{CVPR}, 2025.

\bibitem[Xu et~al.(2024)Xu, Cheng, Gao, Wang, Gao, and Shan]{xu2024instantmesh}
Jiale Xu, Weihao Cheng, Yiming Gao, Xintao Wang, Shenghua Gao, and Ying Shan.
\newblock Instantmesh: Efficient 3d mesh generation from a single image with sparse-view large reconstruction models.
\newblock \emph{arXiv preprint arXiv:2404.07191}, 2024.

\bibitem[Yan et~al.(2023)Yan, Luan, Ha{\v{s}}an, Groueix, Deschaintre, and Zhao]{Yan2023}
Kai Yan, Fujun Luan, Milo{\v{s}} Ha{\v{s}}an, Thibault Groueix, Valentin Deschaintre, and Shuang Zhao.
\newblock {PSDR-Room: Single Photo to Scene using Differentiable Rendering}.
\newblock \emph{SIGGRAPH Asia}, 2023.

\bibitem[Yao et~al.(2025)Yao, Zhang, Yan, Zeng, Zhang, Xu, Yang, Gu, and Yu]{Yao2025}
Kaixin Yao, Longwen Zhang, Xinhao Yan, Yan Zeng, Qixuan Zhang, Lan Xu, Wei Yang, Jiayuan Gu, and Jingyi Yu.
\newblock Cast: Component-aligned 3d scene reconstruction from an rgb image.
\newblock \emph{SIGGRAPH}, 2025.

\bibitem[Yeshwanth et~al.(2023)Yeshwanth, Liu, Nie{\ss}ner, and Dai]{Yeshwanth2023}
Chandan Yeshwanth, Yueh-Cheng Liu, Matthias Nie{\ss}ner, and Angela Dai.
\newblock Scannet++: A high-fidelity dataset of 3d indoor scenes.
\newblock \emph{ICCV}, 2023.

\bibitem[Yin et~al.(2026)Yin, Liu, Wang, Sui, Su, Yang, and Xie]{rw2_fixer}
Ze-Xin Yin, Liu Liu, Xinjie Wang, Wei Sui, Zhizhong Su, Jian Yang, and Jin Xie.
\newblock 3d-fixer: Coarse-to-fine in-place completion for 3d scenes from a single image.
\newblock \emph{CVPR}, 2026.

\bibitem[Yu et~al.(2026)Yu, Talak, Shaikewitz, and Carlone]{rw2_picasso}
Xihang Yu, Rajat Talak, Lorenzo Shaikewitz, and Luca Carlone.
\newblock Picasso: Holistic scene reconstruction with physics-constrained sampling.
\newblock \emph{RSS}, 2026.

\bibitem[Zhang et~al.(2024)Zhang, Bi, Tan, Xiangli, Zhao, Sunkavalli, and Xu]{Zhang2024}
Kai Zhang, Sai Bi, Hao Tan, Yuanbo Xiangli, Nanxuan Zhao, Kalyan Sunkavalli, and Zexiang Xu.
\newblock {GS-LRM: Large Reconstruction Model for 3D Gaussian Splatting}.
\newblock \emph{ECCV}, 2024.

\bibitem[Zhang et~al.(2026)Zhang, Yoo, Wu, Li, Xie, and Tu]{rw2_pixarmesh}
Xiang Zhang, Sohyun Yoo, Hongrui Wu, Chuan Li, Jianwen Xie, and Zhuowen Tu.
\newblock Pixarmesh: Autoregressive mesh-native single-view scene reconstruction.
\newblock \emph{CVPR}, 2026.

\bibitem[Zhao et~al.(2025)Zhao, Zhang, Xu, Chen, Xie, Gao, and Tu]{rw2_depr}
Qingcheng Zhao, Xiang Zhang, Haiyang Xu, Zeyuan Chen, Jianwen Xie, Yuan Gao, and Zhuowen Tu.
\newblock Depr: Depth guided single-view scene reconstruction with instance-level diffusion.
\newblock \emph{ICCV}, 2025.

\bibitem[Zhou et~al.(2024)Zhou, Liu, and Han]{Zhou2024}
Junsheng Zhou, Yu-Shen Liu, and Zhizhong Han.
\newblock {Zero-Shot Scene Reconstruction from Single Images with Deep Prior Assembly}.
\newblock \emph{NeurIPS}, 2024.

\end{thebibliography}
